%% file: jmlr.tex
\documentclass[twoside,11pt]{article}

\usepackage{blindtext}

\usepackage[preprint]{jmlr2e}

\newcommand{\jmlrformat}{}
\input{math_commands.tex}

\usepackage{url}
\usepackage[capitalize,noabbrev]{cleveref}
\crefname{equation}{Eq.}{Eqs.}
\crefname{assumption}{Assumption}{Assumptions}
\crefname{definition}{Definition}{Definitions}
\crefname{theorem}{Theorem}{Theorems}
\crefname{lemma}{Lemma}{Lemmas}
\crefname{proposition}{Proposition}{Propositions}
\crefname{remark}{Remark}{Remarks}
\crefname{corollary}{Corollary}{Corollaries}
\crefname{algorithm}{Algorithm}{Algorithms}

\usepackage{lastpage}
\jmlrheading{23}{2026}{1-\pageref{LastPage}}{1/21; Revised 5/22}{9/22}{21-0000}{Zhiheng Tan, Yuchen Liang, Zhengyang Luo, Liyue Shen, Ness B. Shroff, and Yingbin Liang}

\ShortHeadings{Adaptive Dual Guidance}{Tan, Liang, Luo, Shen, Shroff, and Liang}
\firstpageno{1}

\begin{document}

\title{AdaDual: Adaptive Dual Guidance for Constrained Discrete Diffusion}

\author{\name Zhiheng Tan \email tan.1422@osu.edu \\
       \addr Department of Electrical and Computer Engineering\\
       The Ohio State University\\
       Columbus, OH 43210, USA
       \AND
       \name Yuchen Liang \email yucliang@iu.edu \\
       \addr Department of Computer Science\\
       Indiana University Indianapolis\\
       Indianapolis, IN 46202, USA
       \AND
       \name Zhengyang Luo \email zyluo@umich.edu \\
       \addr Department of Electrical Engineering and Computer Science\\
       University of Michigan\\
       Ann Arbor, MI 48109, USA
       \AND
       \name Liyue Shen \email liyues@umich.edu \\
       \addr Department of Electrical Engineering and Computer Science\\
       University of Michigan\\
       Ann Arbor, MI 48109, USA
       \AND
       \name Ness B. Shroff \email shroff.11@osu.edu \\
       \addr Department of Electrical and Computer Engineering\\
       The Ohio State University\\
       Columbus, OH 43210, USA
       \AND
       \name Yingbin Liang \email liang.889@osu.edu \\
       \addr Department of Electrical and Computer Engineering\\
       The Ohio State University\\
       Columbus, OH 43210, USA
       }

\editor{}

\maketitle

\begin{abstract}
Constrained discrete diffusion aims to sample from a pretrained model conditioned on a user-specified feasible set while preserving generative quality. Classifier-based guidance (CBG) is computationally lightweight, but its globally fixed guidance strength offers limited control over constraint satisfaction. Constrained Discrete Diffusion (CDD) provides more direct control through costly optimization over token probabilities at every reverse step. We introduce Adaptive Dual Guidance (AdaDual), inspired by a local theoretical analysis showing that the CBG strength best approximating the exact conditional transition can vary across states and diffusion steps. AdaDual formulates guidance as a minimum-KL perturbation of the pretrained transition under an interpretable constraint-cost budget, using scalar dual optimization to adapt the guidance strength. We establish a terminal total-variation guarantee for AdaDual. Our analysis highlights the advantage of AdaDual over standard CBG with a fixed guidance strength and establishes geometric convergence of the inner solver up to a controllable stochastic error floor, supporting AdaDual’s computational efficiency. Our experiments demonstrate substantially better constraint satisfaction than the standard CBG, often at comparable computational cost, and comparable or better overall performance than CDD with substantially lower computational overhead.
\end{abstract}%


\input{Introduction}

\input{Background}

\input{Adaptive_Dual_Guidance}

\input{Theoretical_results}

\input{experiment}

\input{Conclusion}

\acks{This work has been supported in part by the Army Research Laboratory under Cooperative Agreement Number W911NF-24-2-0205 and W911NF-23-2-0225, by the U.S. National Science Foundation under the grants: NSF AI Institute (AI-EDGE) 2112471, CNS-2312836, CNS-2225561, CNS-2239677, IIS-2435746, ECCS-2413528 and ECCS-2515482, and by the Office of Naval Research under grant N00014-24-1-2729. The views and conclusions contained in this document are those of the authors and should not be interpreted as representing the official policies, either expressed or implied, of the Army Research Laboratory or the U.S. Government. The U.S. Government is authorized to reproduce and distribute reprints for Government purposes notwithstanding any copyright notation herein.}

\newpage

\appendix

\input{appendix}

\vskip 0.2in
\bibliography{jmlr}

\end{document}

%% file: math_commands.tex
\ifdefined\jmlrformat
  \usepackage{amsmath,amsfonts,bm,mathtools}
  \usepackage{array,booktabs,multirow,float,longtable,arydshln}
  \usepackage{algorithm}
  \usepackage{algpseudocode}
  \usepackage{xcolor}
  \usepackage{subcaption}
\else
  \usepackage{amsmath,amsfonts,bm}
  \usepackage{mathtools}

  \usepackage{booktabs}  
  \usepackage{multirow} 
  \usepackage{float}    

  \usepackage{amsmath,amssymb,amsthm,mathtools}
  \usepackage{array,booktabs,longtable}
  \usepackage{arydshln}
  \usepackage{algorithm}
  \usepackage{algpseudocode}
  \usepackage[numbers,sort&compress]{natbib}

  \usepackage{xcolor}
  \usepackage{graphicx}
  \usepackage{subcaption}
\fi

\def\eqref#1{equation~\ref{#1}}

\def\1{\bm{1}}

\DeclareMathAlphabet{\mathsfit}{\encodingdefault}{\sfdefault}{m}{sl}
\SetMathAlphabet{\mathsfit}{bold}{\encodingdefault}{\sfdefault}{bx}{n}

\newcommand{\E}{\mathbb{E}}

\newcommand{\KL}{D_{\mathrm{KL}}}
\newcommand{\Var}{\mathrm{Var}}

\DeclareMathOperator*{\argmax}{arg\,max}

\DeclareMathOperator{\TV}{TV}  

\DeclareMathOperator*{\osc}{osc}

\ifdefined\jmlrformat

  \newtheorem{lemma}{Lemma}
  \newtheorem{proposition}{Proposition}
  \newtheorem{corollary}{Corollary}
  \newtheorem{definition}{Definition}
  \newtheorem{assumption}{Assumption}
  \newtheorem{remark}{Remark}
\else
  \theoremstyle{plain}
  \newtheorem{theorem}{Theorem}[section]
  \newtheorem{lemma}{Lemma}[section]
  \newtheorem{proposition}{Proposition}[section]
  \newtheorem{corollary}{Corollary}[section]

  \theoremstyle{definition}
  \newtheorem{definition}{Definition}[section]
  \newtheorem{assumption}{Assumption}[section]

  \theoremstyle{remark}
  \newtheorem{remark}{Remark}[section]
\fi

\newcommand{\Prob}{\mathbb{P}}

\newcommand{\cA}{\mathcal{A}}
\newcommand{\cS}{\mathcal{S}}
\newcommand{\X}{\mathcal{X}}
\newcommand{\MASK}{\texttt{[MASK]}}
\newcommand{\wh}{\widehat}
\newcommand{\lmin}{\gamma_{\min}}
\newcommand{\lmax}{\gamma_{\max}}



%% file: Introduction.tex
\section{Introduction}
\label{sec:intro}

Diffusion models \citep{sohldickstein2015,ho2020denoising,song2021score} have emerged as a foundational paradigm in modern generative AI, achieving remarkable success in image synthesis and editing \citep{ho2020denoising,rombach2022high}, video generation \citep{ho2022video}, and speech and audio synthesis \citep{kong2021diffwave}. In parallel, discrete diffusion models have become a powerful approach for generating high-quality structured data in discrete domains, including text and biological sequences \citep{austin2021structured,lou2024discrete,sahoo2024simple,shi2024simplified}. In many applications, however, generated outputs must also satisfy user-specified functional, structural, or safety requirements while preserving the generative quality of the pretrained model. In this work, we adopt a distributional objective for constrained generation: rather than requiring only that individual outputs be feasible, we target the pretrained model conditioned on the constraint set. This conditional target assigns probability only to feasible outputs while preserving their relative probabilities under the pretrained model.


For continuous diffusion models, constraints are commonly incorporated through gradient guidance, projection, or constrained Langevin dynamics \citep{song2023loss,christopher2024constrained,blanke2026strictly, uehara2025inference}, alongside theoretical analyses of conditional diffusion, guidance effects, and score mismatch \citep{fu2024guidance,wu2024guidance,liang2025theory}, as well as convergence guarantees for posterior and constrained samplers \citep{xu2024dpnp,guo2026conditional}.
However, these approaches do not transfer directly to discrete diffusion, where categorical states lack intrinsic gradients and projection onto feasible sets can require combinatorial optimization. Continuous relaxations additionally require rounding, which may alter the sampling dynamics or violate constraints. These challenges motivate methods that operate directly on categorical reverse-transition kernels for constrained discrete diffusion.

Constrained {\em discrete} diffusion models are far less developed than their \emph{continuous} counterparts. An exact conditional process to ensure constraint satisfaction is characterized by a Doob \(h\)-transform, whose guiding function is the probability that a partially denoised state eventually reaches the constraint set \citep{doob1957conditional,huillet2011duality}. Because this guiding function is generally intractable, discrete classifier-based guidance (CBG) replaces it with a learned, time-conditioned classifier score and reweights the categorical reverse transition accordingly \citep{schiff2025simple,nisonoff2025unlocking}. More recently, as a different approach, Constrained Discrete Diffusion
(CDD) enforces the constraint more directly by optimizing the predicted categorical
distribution at each reverse step through a differentiable augmented-Lagrangian projection
\citep{cardei2025constrained}. Both of these approaches have limitations. CBG retains a simple and lightweight reweighting structure but has limited control over constraint satisfaction, potentially leading to high constraint violation rates. CDD provides more direct control over constraint satisfaction but requires computationally expensive 
optimization problem over token probabilities at every reverse step, resulting in slower generation.

The existing literature leaves open a central question: {\em Can we design a principled guidance mechanism for discrete diffusion that provides stronger control over constraint satisfaction while retaining CBG’s lightweight structure and preserving generative quality?} This paper addresses this question by developing a principled guidance framework, supported by theoretical guarantees and empirical validation.

\subsection{Our Contributions}

Our design goal is to retain CBG’s lightweight structure while substantially improving control over constraint satisfaction. Our theoretical analysis reveals a key limitation of fixed-strength CBG: with imperfect classifiers, the guidance strength that best approximates the exact conditional transition can vary across states and diffusion steps. Motivated by this insight, we develop AdaDual, which adapts the guidance strength to local needs through an interpretable constraint-cost budget while minimizing deviation from the pretrained transition. Our specific contributions are as follows.


\begin{enumerate}
    \item We provide a theoretical characterization of the locally preferred guidance strength for CBG. Specifically, we identify the local guidance strength that minimizes the local discrepancy between a CBG transition and the exact Doob transition. The resulting optimality condition has a natural budget interpretation: the guided transition should match the exact conditional transition in terms of its expected learned constraint cost. Because this target generally varies with the current state and denoising step, our analysis shows that the guidance strength should adapt throughout the reverse process rather than remain globally fixed.
    \item Motivated by this characterization, we introduce Adaptive Dual Guidance (AdaDual). Its central design idea is to strengthen constraint control by imposing an explicit budget on the expected learned constraint cost and adapting the guidance strength to meet this budget. Because the target associated with the exact conditional transition is unavailable, we use a prescribed budget and formulate guidance as a minimum-KL perturbation of the pretrained transition subject to this budget. 
The resulting scalar dual variable serves as the adaptive guidance strength, enabling local constraint control across states and diffusion steps while retaining CBG’s lightweight reweighting structure.
    

\item We establish a terminal total-variation guarantee for AdaDual relative to the data conditional distribution, separating finite inner-solver error, systematic guidance error, and pretrained-model error. The inner-solver error arises from approximating each local dual optimal solution and decreases geometrically with the number of inner iterations up to a controllable stochastic error floor, supporting lightweight inner optimization. The systematic guidance error captures the discrepancy induced by the prescribed budget schedule and imperfections in the learned classifier. Finally, the pretrained-model error measures the discrepancy between the pretrained terminal distribution and the data distribution.

    
    

    
    \item We demonstrate substantial improvements in constraint satisfaction on synthesis-accessibility-constrained molecule generation and toxicity-constrained text generation while maintaining competitive generative quality. In particular, AdaDual achieves markedly better constraint satisfaction than the standard CBG with fixed strength, often at comparable computational cost. Compared with CDD, it achieves comparable or better overall performance with substantially lower computational overhead, offering a strong balance between constraint control, generative quality, and efficiency.

\end{enumerate}

\subsection{Related Work}

\paragraph{Discrete diffusion models.}
Discrete denoising diffusion models extend diffusion-based generation to categorical state spaces through structured transition kernels \citep{austin2021structured}. Subsequent work developed continuous-time discrete diffusion based on density-ratio estimation
\citep{lou2024discrete} and simplified masked-diffusion objectives and samplers
\citep{sahoo2024simple,shi2024simplified}. Recent algorithmic work has further expanded this design space by enabling self-correction and more flexible sampling. GIDD combines masking and uniform corruption to allow earlier predictions to be revised, ReMDM equips pretrained masked models with a principled remasking sampler for iterative refinement, and information-gain decoding selects token updates according to their downstream reduction in uncertainty \citep{vonrutte2025gidd,wang2025remdm,yang2026infogain}. Complementary theory has established convergence guarantees first for uniform-rate models \citep{zhang2025convergence,ren2025stoc-int,dmitriev2026efficient,liang2025sampler} and, more recently, for absorbing and masked models \citep{liang2025absorb,dmitriev2026efficient,liang2026sharp,li2025mask,chen2025mask}. These advances have shown the competitiveness of discrete diffusion models for language and other structured domains, with the ability to revise multiple positions and ensure global consistency during generation. Our work does not modify the training objective or the pretrained diffusion model; it studies how to condition its inference-time transitions on a terminal feasibility event.

\paragraph{Guidance-based conditional sampling for discrete diffusion models.}
Constrained generation can be seen as a special case for conditional generation, for which guidance-based methods have shown to be effective for discrete diffusion models. For discrete models, vanilla guidance methods typically construct guided transition rates or directly re-weight categorical reverse transitions \citep{nisonoff2025unlocking,schiff2025simple}. More recent guidance-based methods learn the guidance term at inference-time by freezing the pretrained model and apply such a guidance typically through resampling or rejection sampling techniques \citep{li2024derivative,zhao2024probabilistic,madhow2026learnable,wu2023practical,zhao2024probabilistic}.
These samplers are closely connected to Doob transforms but typically require accurate future-value estimates, additional particles, or repeated proposals. Our design of AdaDual retains the simple classifier tilt of discrete CBG, but replaces its globally tuned strength with the dual solution of a local, budgeted KL projection.


\paragraph{Optimization-based constraint enforcement for discrete diffusion models.}
Different from guidance-based techniques, an alternative line of work enforces the constraints directly through optimization. Constrained Discrete Diffusion (CDD) optimizes the predicted categorical distribution at each reverse step through a differentiable augmented-Lagrangian projection \citep{cardei2025constrained}. Unlike scalar classifier-based reweighting, this direct approach requires a high-dimensional inner optimization over token probabilities.
More closely related, \citet{tomasi2026primal} formulate constrained discrete decoding as a KL-regularized problem and update a trajectory-level multiplier from cumulative realized constraint slack using token-level contribution scores. 
Our proposed method instead imposes a budget on the expected learned constraint cost under the full next-state transition and re-solves the resulting local dual problem at each visited state. Correspondingly, whereas their analysis controls cumulative constraint violation and regret, our analysis bounds the terminal total-variation error of AdaDual.


\paragraph{Constrained sampling in continuous diffusion.}
For continuous diffusion models, constraints are commonly incorporated by adding gradients of differentiable losses to the reverse dynamics, projecting intermediate iterates onto feasible sets, or introducing constrained Langevin dynamics that progressively enforce feasibility \citep{song2023loss,christopher2024constrained,blanke2026strictly}. \citet{uehara2025inference} provide a unified review of these and other inference-time guidance and alignment techniques. Complementary theoretical work characterizes classifier and classifier-free guidance, robustness to score approximation, and hard conditioning through Doob (h)-transforms \citep{fu2024guidance,wu2024guidance,xu2024dpnp,liang2025theory,guo2026conditional}. These methods, however, do not transfer directly to discrete diffusion. Gradient guidance and Langevin updates assume vector-valued states that admit infinitesimal additive perturbations, while projection-based methods require a continuous geometry and a tractable projection operator. In discrete diffusion, states are categorical or combinatorial and evolve through transition probabilities or jump rates; gradients with respect to the state are not intrinsically defined, and projection onto a discrete feasible set generally becomes a combinatorial problem. Continuous relaxations would additionally require a surrogate geometry and a rounding procedure, which need not preserve either the pretrained reverse dynamics or constraint satisfaction. Constrained discrete diffusion therefore requires methods that operate directly on the categorical reverse-transition kernel, as AdaDual does through a locally budgeted KL projection.

\subsection{Organization}

The remainder of the paper is organized as follows. \Cref{sec:setting} introduces masked diffusion, constrained generation, and the Doob conditional sampler. \Cref{sec:standard-cbg} characterizes locally optimal CBG strengths that motivates adaptive guidance. \Cref{sec:method-derivation} proposes AdaDual’s primal–dual formulation and algorithm. \Cref{sec:convergence} establishes its terminal total-variation guarantee. \Cref{sec:experiments} evaluates constrained molecule and text generation, and \Cref{sec:conclusion} concludes. The appendices provide proofs, extended experiments, and the AdaDual-Lite variant.

%% file: Background.tex
\section{Background}
\label{sec:setting}
\label{sec:discrete-diffusion}\label{sec:constrained-generation}\label{sec:classifier-training}\label{sec:guidance-background}

This section introduces the probabilistic framework for constrained discrete diffusion. We first review (masked) discrete diffusion. We then formulate terminal-set-constrained generation, and characterize its exact conditional sampler through the Doob $h$-transform, and finally introduce a learned classifier score as a tractable approximation to the intractable true classifier score.

\paragraph{Discrete diffusion.} We consider discrete diffusion models over length-$L$ sequences, where each token takes values in a vocabulary $\X$ consisting of all possible token states, such as words or subword units in text. The forward process progressively corrupts a clean sequence by transitioning tokens from their original states to other states over diffusion time $t\in[0,T]$. The model learns the corresponding reverse process to progressively denoise corrupted sequences and recover clean samples.

For masked diffusion models \citep{sahoo2024simple,shi2024simplified}, the vocabulary $\X$ contains ordinary tokens and a special masking symbol $\MASK$. The forward process acts independently on each position $\ell\in{1,\ldots,L}$: at time $t$, the original token $x_0^\ell$ is retained with probability $\alpha_t$ and replaced by $\MASK$ otherwise,
\begin{equation}
q_t(x_t^\ell\mid x_0^\ell)
=\mathrm{Cat}\bigl(x_t^\ell;\alpha_t x_0^\ell+(1-\alpha_t)\MASK\bigr),
\label{eq:forward-marginal}
\end{equation}
where $\mathrm{Cat}(x;\mathbf{p})$ denotes the probability of outcome $x$ under a categorical distribution with probability vector $\mathbf{p}$, and tokens are represented by their one-hot vectors. The noise schedule $\alpha_t$ decreases from $\alpha_0=1$ to $\alpha_T=0$, gradually transforming a clean sequence into a fully masked sequence.


The reverse process generates a sequence by progressively filling in masked positions. At each step from time $t$ to an earlier time $s<t$, previously revealed tokens remain unchanged, while masked positions either remain masked or are filled with tokens predicted using the current sequence as context. The noise schedule determines the probability of revealing each masked position, and a neural network $\mathrm{x}_\theta^\ell(x_t,t)$ predicts a distribution over the ordinary tokens that could fill it. These predictions define the reverse transition by averaging the forward posterior over possible clean tokens:
\begin{equation}
p_\theta(x_s^\ell\mid x_t)
=
\sum_{a\in\X\setminus\{\MASK\}}
q(x_s^\ell\mid x_t^\ell,x_0^\ell=a)
\bigl[\mathrm{x}_\theta^\ell(x_t,t)\bigr]_a,
\end{equation}
where $\bigl[\mathrm{x}_\theta^\ell(x_t,t)\bigr]_a$ is the predicted probability that the clean token at position $\ell$ is $a$. Then, evaluating this posterior mixture for the masked forward process yields the following closed-form transition: for $s<t$, the reverse transition at each position $\ell$ is
\begin{equation}
  p_\theta(x_{s}^l\mid x_t)
  =\begin{cases}
    \mathrm{Cat}(x_{s}^l;\,x_t^l), & x_t^l\neq\MASK,\\[4pt]
    \mathrm{Cat}\!\Bigl(x_{s}^l;\,
      \dfrac{(1-\alpha_{s})\MASK+(\alpha_{s}-\alpha_t)\,\mathrm{x}_\theta^l(x_t,t)}
            {1-\alpha_t}\Bigr), & x_t^l=\MASK.
  \end{cases}
  \label{eq:reverse-kernel}
\end{equation}
Thus, an unmasked token remains unchanged, while a masked token is revealed with probability $(\alpha_s-\alpha_t)/(1-\alpha_t)$, with its state sampled from $\mathrm{x}_\theta^\ell(x_t,t)$. Conditioned on the current sequence $x_t$, updates at different positions are sampled independently, yielding the sequence-level transition kernel $p_\theta(x_s\mid x_t)=\prod_{\ell=1}^{L}p_\theta(x_s^\ell\mid x_t)$. Sampling begins with a fully masked sequence at diffusion time $T$ and repeatedly applies these reverse transitions to obtain a clean sample at time $0$, whose distribution approximates the data distribution $p_{\mathrm{data}}$.

For the remainder of this paper, we index time in the \emph{sampling} direction: sampling time $t=0$ corresponds to noise and $t=T$ corresponds to data. Under this convention, sampling proceeds along a grid $0=t_0<t_1<\dots<t_K=T$, starting from $x_{t_0}=\MASK^L$ and drawing $x_{t_{k+1}}\sim p_\theta(\cdot\mid x_{t_k})$ for $k=0,\dots,K-1$, until it reaches the clean sample $x_{t_K}$. We denote the resulting random trajectory by $X_{t_0},\dots,X_{t_K}$, with realizations $x_{t_k}\in\X^L$, and write $\mathbb P_\theta$ and $\E_\theta$ for probability and expectation under its joint law. We treat the pretrained one-step kernel $p_\theta(\cdot\mid x_{t_k})$ as a fixed primitive throughout.


\paragraph{The constrained generation problem.} In constrained discrete diffusion, a constraint is specified by a \emph{constraint set} $\cS\subseteq\X^L$ containing all clean sequences that satisfy it. Our goal is to generate constraint-satisfying sequences while retaining the generative quality of the pretrained model. To this end, we target the conditional distribution $p_\theta^K(\cdot\mid\cS)$, where $p_\theta^K$ denotes the unconditional distribution of the terminal sample $X_{t_K}$ under the pretrained reverse process, and we assume $p_\theta^K(\cS)>0$. When the pretrained model exactly matches the data distribution, this target coincides with $p_{\mathrm{data}}(\cdot\mid\cS)$.

In the following, we define the notion of \textit{classifier score} for a partially denoised state $x$ at step $t_k$ to be the probability that continuing the pretrained reverse process from $x$ produces a terminal sample in $\cS$.
\begin{definition}[True classifier score and Doob kernel]
\label{def:true-doob}
For a terminal constraint set $\cS$ with $p_\theta^K(\cS)>0$, define the true classifier score 
\begin{equation}
  r^*_{t_k}(x)
  :=\mathbb P_\theta(X_{t_K}\in\cS\mid X_{t_k}=x)
  =\E_\theta
    [\mathbf 1_{\{X_{t_K}\in\cS\}}\mid X_{t_k}=x]\in[0,1].
  \label{eq:true-classifier-score}
\end{equation}

For $r^*_{t_k}(x)>0$, the corresponding Doob kernel at diffusion step $k$ with current state $X_{t_k} = x$ is
\[
  D_k(X_{t_{k+1}} = y\mid X_{t_k} = x)
  :=p_\theta(y\mid x)
    \frac{r^*_{t_{k+1}}(y)}{r^*_{t_k}(x)}.
\]

For $r^*_{t_k}(x)=0$, we set $D_k(\cdot\mid x):=p_\theta(\cdot\mid x)$.
\end{definition}

The classifier score measures the probability of eventual feasibility (i.e., constraint satisfaction) during sampling and reduces to the feasibility indicator at the terminal step:
$r^*_{t_K}(x)=\mathbf 1_{\{x\in\cS\}}$.
Conditioning on the next state yields the backward recursion
\begin{equation}
r^*_{t_k}(x)
=
\sum_{y\in\X^L}
p_\theta(y\mid x)\,r^*_{t_{k+1}}(y),
\label{eq:committor-harmonic}
\end{equation}
which ensures that $D_k(\cdot\mid x)$ is normalized whenever $r^*_{t_k}(x)>0$. The kernels $D_k$ define the \emph{Doob $h$-transform} \citep{doob1957conditional} of the pretrained reverse process. Starting from $\MASK^L$ and applying $D_0,\ldots,D_{K-1}$ yields exactly the pretrained reverse process conditioned on $X_{t_K}\in\cS$, so its terminal distribution is $p_\theta^K(\cdot\mid\cS)$. This exact conditional sampler serves as the benchmark for the guided samplers considered in the following discussion and analysis.

In practice, however, computing the true classifier score \(r^*_{t_k}(x)\) requires marginalizing over all possible future reverse trajectories from \(x\) and is therefore generally analytically intractable. Following standard practice in classifier-based guidance \citep{schiff2025simple,nisonoff2025unlocking}, we train a time-conditioned classifier \(\widehat r_{t_k}(x)\) to estimate the probability that continuing the reverse process from \(x\) produces a terminal sample in \(\mathcal S\). We call \(\widehat r_{t_k}(x)\) the \emph{learned classifier score} and use it as a tractable approximation to \(r^*_{t_k}(x)\).


\section{Classifier-Based Guidance: A Local Theory of Guidance Strength}
\label{sec:standard-cbg}

In this section, we first introduce classifier-based guidance (CBG). We then characterize locally optimal guidance strengths by analyzing the KL discrepancy between the guided and exact Doob transitions. This analysis inspires our adaptive guidance method proposed in \Cref{sec:method-derivation}, which adjusts the guidance strength across diffusion steps and states.

\paragraph{Classifier-based guidance.}
The constrained generation problem in \Cref{sec:setting} can be viewed as a special instance of conditional diffusion, where the conditioning event is simply an indicator function of the set where the terminal constraint is satisfied. Under this interpretation, classifier-based guidance (CBG) \citep{dhariwal2021diffusion,schiff2025simple,nisonoff2025unlocking} provides a natural mechanism for steering the reverse process toward the constrained target. Specifically, CBG uses a learned classifier score $\wh r_{t_k}(x)$ and a fixed guidance strength $\gamma\geq0$ to tilt the pretrained reverse process toward the satisfaction of a terminal constraint.  Starting from $X_{t_0}=\MASK^L$, it samples $X_{t_{k+1}}$ from the guided transition kernel $q_k^\gamma(\cdot\mid X_{t_k}),$ where
\begin{equation}
\begin{aligned}
  q_k^\gamma(y\mid x)
  :=
  \frac{p_\theta(y\mid x)\,
        \wh r_{t_{k+1}}(y)^\gamma}
       {Z_k(\gamma;x)},
  \qquad
  Z_k(\gamma;x)
  :=\sum_z p_\theta(z\mid x)\,
       \wh r_{t_{k+1}}(z)^\gamma.
\end{aligned}
  \label{eq:standard-cbg-kernel}
\end{equation}
Here, $Z_k(\gamma;x)$ is the normalizing constant, assumed to be positive. Setting $\gamma=0$ recovers the pretrained reverse process, with the convention $\wh r(\cdot)^0\equiv1$; increasing $\gamma$ places greater weight on candidate states with higher predicted probabilities of eventual feasibility. 

\paragraph{Which $\gamma$ should we choose: a theoretical analysis.} If the classifier is exact at every step, $\wh r_{t_k}=r^*_{t_k}$, then setting $\gamma=1$ and applying the backward identity in \Cref{eq:committor-harmonic} gives
\[
Z_k(1;x)=r^*_{t_k}(x),
\qquad
q_k^1(y\mid x)=D_k(y\mid x),
\]
whenever $r^*_{t_k}(x)>0$. Thus, with an exact classifier under unit guidance strength (i.e., $\gamma=1$), CBG reproduces the Doob transitions and samples exactly from the constrained target $p_\theta^K(\cdot\mid\cS)$.
In practice, however, learned classifiers are imperfect, and guidance strength is often tuned beyond the nominal choice \(\gamma=1\) to balance condition satisfaction with sample quality or diversity \citep{dhariwal2021diffusion,schiff2025simple,nisonoff2025unlocking}. We next theoretically characterize the guidance strength $\gamma$ that minimizes the local KL discrepancy between the guided transition and the exact Doob transition. This analysis shows how the preferred strength depends on the classifier's errors and can vary with both the current state and the diffusion step, motivating our design of adaptive guidance throughout the reverse process to be presented in \Cref{sec:method-derivation}.



Recall from \Cref{eq:standard-cbg-kernel} that CBG defines a family of guided transitions $q_k^\gamma(\cdot\mid x)$ indexed by the guidance strength $\gamma\geq0$. We analyze this family locally, at each diffusion step $k$ and current state $x$, to characterize the strength that best approximates the exact Doob transition. The resulting optimal strength may depend on both $k$ and $x$.

To quantify the discrepancy between a guided transition and its Doob counterpart, define the true alive candidate set
\begin{equation}
\cA_k(x):=\{ y\in\X^L: p_\theta(y\mid x)>0,\ r^*_{t_{k+1}}(y)>0 \}.
\label{eq:cbg-alive-set}
\end{equation}
This set contains the next states reachable from $x$ for which the pretrained reverse process has a positive probability of producing a feasible (i.e., constraint-satisfying) terminal sample. When $r^*_{t_k}(x)>0$, define the leakage probability
\begin{equation}
\ell_k^\gamma(x)
:=
q_k^\gamma(\cA_k(x)^c\mid x),
\label{eq:cbg-leakage}
\end{equation}
and set $\ell_k^\gamma(x):=1$ when $r^*_{t_k}(x)=0$. Thus, leakage $\ell_k^\gamma(x)$ measures the probability of transitioning to a state from which the terminal constraint can no longer be satisfied under the pretrained reverse process. 

The following theorem decomposes the local reverse-KL discrepancy between the CBG and Doob transitions and characterizes the guidance strength that minimizes it.

\begin{theorem}[Local reverse-KL decomposition and optimal CBG strength]
\label{thm:cbg-reverse-kl}
Fix a diffusion step $k$ and a current state $x$ with $r^*_{t_k}(x)>0$. Suppose $\wh r_{t_{k+1}}$ is strictly positive on $\{y:p_\theta(y\mid x)>0\}$. Then, for every $\gamma\geq0$,
\begin{equation}
\begin{aligned}
  \KL\!\left(D_k(\cdot\mid x)\,\middle\|\,q_k^\gamma(\cdot\mid x)\right)
  &=-\log\!\left(1-\ell_k^\gamma(x)\right)+\KL\!\left(
    D_k(\cdot\mid x)\,\middle\|\,
    q_k^\gamma(\cdot\mid x,\cA_k(x))
  \right),
\end{aligned}
\label{eq:cbg-reverse-kl-decomposition}
\end{equation}
where $q_k^\gamma(\cdot\mid x,\cA_k(x))$ denotes the guided transition conditioned on the next state belonging to $\cA_k(x)$.

Moreover, for this fixed pair $(k,x)$, the local discrepancy
\[
F_{k,x}(\gamma)
:=
\KL\!\left(
D_k(\cdot\mid x)\,\middle\|\,q_k^\gamma(\cdot\mid x)
\right)
\]
is convex in $\gamma$. A finite $\gamma>0$ is a global minimizer of $F_{k,x}$ over $[0,\infty)$ if and only if
\begin{equation}
\E_{q_k^\gamma(\cdot\mid x)}
\!\left[\log\wh r_{t_{k+1}}(X_{t_{k+1}})\right]
=
\E_{D_k(\cdot\mid x)}
\!\left[\log\wh r_{t_{k+1}}(X_{t_{k+1}})\right].
\label{eq:cbg-optimal-gamma}
\end{equation}
\end{theorem}
The proof is given in Appendix~\ref{app:proof-cbg-kl}. The theorem shows that the guidance strength preferred by the local KL criterion may depend on both the diffusion step $k$ and the current state $x$. A single global value of $\gamma$ cannot generally accommodate this variation, motivating the need of an adaptive guidance along the denoising trajectory. However, directly solving \cref{eq:cbg-optimal-gamma} is generally intractable: the Doob kernel $D_k$ depends on the unknown true classifier score $r^*$, and exact evaluation of the expectations requires summing over a potentially exponentially large next-state space. These challenges motivate our design of an algorithm in \Cref{sec:method-derivation} that adapts the guidance strength in a principled and computationally tractable manner.



%% file: Adaptive_Dual_Guidance.tex
\section{AdaDual: an Adaptive Dual Guidance Approach}
\label{sec:method-derivation}

This section develops the Adaptive Dual Guidance (AdaDual) method, motivated by the local KL analysis in the preceding section.
Formal proofs are provided in Appendix~\ref{app:sec3-proofs}.

\subsection{A Primal--Dual Formulation for Adaptive Guidance}
\label{sec:per-step-projection}
\label{sec:kkt-tilt}

The optimality condition in \Cref{eq:cbg-optimal-gamma} characterizes the locally optimal guidance strength by matching the expected learned constraint cost $\mathbb{E}[-\log \widehat{r}_{t_{k+1}}(\cdot)]$  under the guided transition to its expectation under the exact Doob transition. Although the latter expectation is unavailable, this characterization suggests selecting guidance through a target on the expected cost. We therefore prescribe a per-step budget $C_k$ and seek a transition that satisfies this budget while minimizing its KL divergence from the pretrained transition. This provides a controllable surrogate for the local Doob-matching criterion.

Specifically, at diffusion step $k$ and current state $x$, we consider the constrained optimization problem
\begin{equation}
  \min_{q_k(\cdot\mid x)}
  \KL\!\left(q_k(\cdot\mid x)\,\middle\|\,p_\theta(\cdot\mid x)\right)
  \quad\text{s.t.}\quad
  \E_{q_k(\cdot\mid x)}
  \!\left[-\log\wh r_{t_{k+1}}(X_{t_{k+1}})\right]\leq C_k .
  \label{eq:per-step-projection}
\end{equation}
where $C_k\geq0$ is the prescribed budget and $q_k(\cdot\mid x)$ ranges over the probability simplex on the support of $p_\theta(\cdot\mid x)$. The budget sets the required level of predicted feasibility, and the KL objective minimizes the deviation from the pretrained transition. A smaller $C_k$ tightens the feasibility requirement, whereas a larger $C_k$ permits a transition closer to the pretrained kernel.

Suppose that $\wh r_{t_{k+1}}$ is strictly positive on the support of $p_\theta(\cdot\mid x)$. Define the minimum of the learned constraint cost over candidate states by
$c_{k,\min}(x):=\min_{y:p_\theta(y\mid x)>0}[-\log\wh r_{t_{k+1}}(y)]$. The Lagrangian of \Cref{eq:per-step-projection} is
\begin{equation}
\mathcal L_k(q,\gamma;x)
:=
\KL\!\left(q\,\middle\|\,p_\theta(\cdot\mid x)\right)
+
\gamma\left(
\E_{Y\sim q}\!\left[-\log\wh r_{t_{k+1}}(Y)\right]-C_k
\right),
\qquad \gamma\geq0,
\label{eq:per-step-lagrangian}
\end{equation}
where $q$ ranges over probability distributions supported on
$\{y:p_\theta(y\mid x)>0\}$. With a slight abuse of notation, we also denote the Lagrange multiplier by \(\gamma\), as it will be interpreted as the guidance strength in the resulting CBG transition. 

Then, the associated dual problem of the constrained problem~\Cref{eq:per-step-projection} is given by
\begin{align}\label{eq:per-step-dual}
\max_{\gamma\geq0}g_k(\gamma;x), \quad \text{where}\quad g_k(\gamma;x)
:=
\min_q\mathcal L_k(q,\gamma;x)
=
-\log Z_k(\gamma;x)-\gamma C_k,
\end{align}
where $Z_k(\gamma;x)=\sum_y p_\theta(y\mid x)\wh r_{t_{k+1}}(y)^\gamma$. 

The following theorem identifies the solution of the constrained transition problem~\Cref{eq:per-step-projection} as a CBG kernel whose guidance strength is an optimal dual multiplier.
\begin{theorem}[Primal--dual characterization of the optimal guided transition]\label{thm:primal-dual}
For a diffusion step $k$ and current state $x$, suppose that
$\widehat r_{t_{k+1}}$ is positive on the support of
$p_\theta(\cdot\mid x)$ and that $C_k>c_{k,\min}(x)$.
Then strong duality holds between the constrained transition problem~\Cref{eq:per-step-projection}
and its Lagrange dual problem~\Cref{eq:per-step-dual}. 

Moreover, the dual problem admits a finite maximizer
\[
\gamma_k^\dagger(x)
\in \operatorname*{arg\,max}_{\gamma\ge0} g_k(\gamma;x).
\]
For any such maximizer, the unique solution of
\Cref{eq:per-step-projection} is
\begin{equation}
q_k^{\mathrm{opt}}(y\mid x)
=
q_k^{\gamma_k^\dagger(x)}(y\mid x)
=
\frac{
p_\theta(y\mid x)
\wh r_{t_{k+1}}(y)^{\gamma_k^\dagger(x)}
}{
Z_k(\gamma_k^\dagger(x);x)
}.
\label{eq:optimal-guided-transition}
\end{equation}
\end{theorem}
The proof is given in Appendix~\ref{app:proof-primal-dual}.
\Cref{thm:primal-dual} shows that the optimal solution to the constrained problem \Cref{eq:per-step-projection} is exactly the CBG kernel with guidance strength equal to the optimal dual multiplier $\gamma_k^\dagger(x)$, which can depend on both the current state and the diffusion step.

\subsection{Adaptive Dual Guidance Algorithm}
\label{sec:dual-solve}
\label{sec:budget-map}


\Cref{thm:cbg-reverse-kl} shows that standard CBG with a fixed guidance strength is generally not locally optimal: the strength that minimizes the KL discrepancy from the exact Doob transition can vary across states and diffusion steps. Building on this characterization, \Cref{thm:primal-dual} identifies the optimal strength for the budgeted surrogate problem as the dual multiplier. Our design will therefore {\em adapt} the guidance strength by solving for the optimal dual multiplier \(\gamma_k^\dagger(x)\) at each step \(k\) and state \(x\), and use \Cref{eq:optimal-guided-transition} to construct the corresponding guided transition.

\paragraph{Box-constrained dual problem.} When $C_k>c_{k,\min}(x)$, the budget constraint in \Cref{eq:per-step-projection} is strictly feasible. Slater's condition then holds \citep[Section~5.2.3]{boyd2004convex}, and \Cref{thm:primal-dual} guarantees that a finite dual maximizer yields the unique primal optimizer. Strict feasibility may fail at some visited states, however. If $C_k=c_{k,\min}(x)$, the dual supremum may be approached only as $\gamma\to\infty$; if $C_k<c_{k,\min}(x)$, the primal problem is infeasible and the dual objective is unbounded above (see \Cref{rem:degenerate-budget}). To ensure a well-defined finite optimizer without checking feasibility at every state, we restrict the dual optimization to a compact interval:
\begin{equation}
\gamma_k^*(x)
\in
\argmax_{\gamma\in\Gamma}g_k(\gamma;x),
\qquad
\Gamma=[\gamma_{\min},\gamma_{\max}],
\qquad
0\leq\gamma_{\min}<\gamma_{\max}<\infty.
\label{eq:exact-dual-optimizer}
\end{equation}
If an optimizer of the unrestricted dual problem lies in $\Gamma$, it remains optimal for \Cref{eq:exact-dual-optimizer}. Otherwise, a boundary optimizer yields the expected cost closest to the prescribed budget within the allowed guidance range. Appendix~\ref{app:boxed-dual-details} provides the details. We then solve \Cref{eq:exact-dual-optimizer} using projected stochastic gradient ascent on $\Gamma$.



\begin{algorithm}[t]
\caption{AdaDual: Adaptive Dual Guidance}
\label{alg:adadual-transition}
\begin{algorithmic}[1]
\Require pretrained kernel $p_\theta$; learned score $\wh r$; budgets
  $\{C_k\}_{k=0}^{K-1}$; box $\Gamma=[\lmin,\lmax]$; step size $\rho$;
  inner iterations $J$; Monte Carlo samples per iteration $n$; initialization
  $\gamma_0\in\Gamma$
\State $X_{t_0}\gets\MASK^L$;\quad $\wh\gamma_{-1}\gets\gamma_0$
\For{$k=0,1,\ldots,K-1$}
  \State $x\gets X_{t_k}$;\quad $\gamma_{k,0}\gets\wh\gamma_{k-1}$
    \Comment{warm start from the previous step}
  \For{$j=1,\ldots,J$}
    \Comment{solve dual $g_k(\cdot\,;x)$}
    \State draw Monte Carlo samples $Y_{k,j,1},\ldots,Y_{k,j,n}
      \overset{\text{i.i.d.}}{\sim}q_k^{\gamma_{k,j-1}}(\cdot\mid x)$
    \State $\wh g'_{k,j}\gets\frac1n\sum_{i=1}^n
      \bigl[-\log\wh r_{t_{k+1}}(Y_{k,j,i})\bigr]-C_k$
      \Comment{unbiased for $g_k'(\gamma_{k,j-1};x)$}
    \State $\gamma_{k,j}\gets\Pi_\Gamma\bigl(\gamma_{k,j-1}
      +\rho\,\wh g'_{k,j}\bigr)$
      \Comment{projected dual ascent, \Cref{eq:adadual-inner-update}}
  \EndFor
  \State $\wh\gamma_k\gets\gamma_{k,J}$
  \State draw $X_{t_{k+1}}\sim q_k^{\wh\gamma_k}(\cdot\mid x)$
    \Comment{State transition}
\EndFor
\State \Return $X_{t_K}$
\end{algorithmic}
\end{algorithm}

\paragraph{\textbf{Adaptive Dual Guidance (AdaDual)} Algorithm.} We propose the AdaDual algorithm (see~\Cref{alg:adadual-transition}), which follows a nested outer--inner structure.  At each diffusion step
$k\in\{0,1,\ldots,K-1\}$ with current state $X_{t_k}=x$, it invokes an
inner optimization loop to approximately solve the local box-constrained dual problem. Once
the inner loop returns $\wh\gamma_k$, the outer diffusion loop uses the
corresponding guided kernel $q_k^{\wh\gamma_k}(\cdot\mid x)$ to sample
the next state $X_{t_{k+1}}$.
Specifically, the inner loop performs $J$ iterations of projected
stochastic gradient ascent.  At iteration $j$, it draws $n$ independent Monte Carlo samples $Y_{k,j,1},\ldots,Y_{k,j,n}$ from
$q_k^{\gamma_{k,j-1}}(\cdot\mid x)$ to estimate the dual gradient and applies the gradient-ascent step
\begin{equation}
  \gamma_{k,j}
  =\Pi_\Gamma\!\left(
    \gamma_{k,j-1}
    -\rho\left[\frac1n\sum_{i=1}^n
      \log\wh r_{t_{k+1}}(Y_{k,j,i})+C_k\right]\right),
  \label{eq:adadual-inner-update}
\end{equation}
where $\rho>0$ is the step size and $\Pi_\Gamma$ denotes the projection onto $\Gamma$. After $J$ inner iterations, $\wh\gamma_k:=\gamma_{k,J}$ serves as an
approximation to the local dual optimizer $\gamma_k^*(x)$. The outer loop then draws
$X_{t_{k+1}}\sim q_k^{\wh\gamma_k}(\cdot\mid x)$
and proceeds to the next diffusion step.

The pretrained transition $p_\theta(\cdot\mid x)$ is computed once and cached at each outer step. Since the guided kernels only reweight this cached distribution by $\wh r_{t_{k+1}}^\gamma$, the inner loop requires no additional evaluations of the pretrained diffusion model.

\paragraph{Choosing the budget schedule.}
Algorithm~\ref{alg:adadual-transition} requires a choice of the budget $C_k$ at each reverse step. Rather than tuning all $K$ budgets independently, we use either a constant schedule of $C_k=C$ for $k=1,\ldots,K$, or a log-linear schedule given by
\[
C_k=C^{\max}\left(\frac{C^{\min}}{C^{\max}}\right)^{k/(K-1)}, \quad \text{for } k=1,\ldots,K.
\]
Both parameterizations avoid tuning a separate budget at every step. 

Our experiments demonstrate that even a constant schedule is highly effective. Their specific settings and empirical comparison are provided in Appendix~\ref{app:experimental-details}.


\subsection{Advantage of AdaDual with Comparison to CBG}
\label{sec:compare_adadual_cbg}



The dual formulation clarifies the design rationale of AdaDual and its advantage over CBG with a fixed guidance strength. Specifically, AdaDual uses an explicit budget on the expected learned constraint cost as its primary design parameter. In comparison, CBG with a fixed guidance strength chooses a single $\gamma>0$ for all diffusion steps and states, implicitly inducing the local cost budget
\begin{equation}
C_k(\gamma;x)
:=
\E_{q_k^\gamma(\cdot\mid x)}
\bigl[-\log\wh r_{t_{k+1}}(X_{t_{k+1}})\bigr].
\label{eq:implicit-budget}
\end{equation}
Because this budget varies with both $k$ and $x$, a single global $\gamma$ can impose stricter or looser requirements on predicted feasibility than desired. AdaDual reverses this mapping: it prescribes the interpretable budget $C_k$ and solves the associated local dual problem for the corresponding guidance strength at each visited state. This makes the desired level of predicted feasibility explicit while allowing the guidance strength to adapt across steps and states.
This comparison is a design rationale rather than a formal guarantee; the practical benefit of AdaDual is evaluated in Section~\ref{sec:experiments}. Empirical trajectories illustrating this state- and step-dependent adaptation are provided in \Cref{app:gamma-traj}.


%% file: Theoretical_results.tex
\section{Theoretical Results}
\label{sec:convergence}

In this section, we establish a terminal total-variation (TV) guarantee for AdaDual. Overall, under some regularity assumptions, 
\Cref{thm:main-tv} bounds the TV distance between the terminal and the data conditional distribution $p_{\mathrm{data}}(\cdot\mid\cS)$ by finite inner-solver error, systematic guidance error, and error inherited from the pretrained model.

\subsection{Analysis Setup}

\label{sec:doob-connection}

Let $Q^*$ and $q_K^*$ denote the path law and terminal marginal of the reference chain that uses $q_k^{\gamma_k^*(X_{t_k})}(\cdot\mid X_{t_k})$ at step $k$, where $\gamma_k^*(x)$ is defined in \Cref{eq:exact-dual-optimizer}.  Let $\wh Q$ and $\wh q_K$ denote the corresponding path law and terminal marginal of Algorithm~\ref{alg:adadual-transition}, after marginalizing over the inner Monte Carlo samples.  Thus, $Q^*$ and $\wh Q$ use the same \textit{learned} score, budget schedule, and guidance box; $\wh Q$ differs from $Q^*$ only because the multiplier $\wh\gamma_k$ is obtained from a finite-step stochastic optimization solver.

The following assumptions are adopted in our analysis. 
\begin{assumption}[Uniformly bounded learned classifier score]
\label{ass:imperfect}
There exists a constant $0<\underline r\leq1$ such that, for every diffusion
step $k$, every current state $x$, and every $y\in\mathcal X^L$,
\[
  \underline r\leq\wh r_{t_{k+1}}(y)\leq1,
  \qquad
  R:=-\log\underline r.
\]
\end{assumption}

\Cref{ass:imperfect} can be satisfied by by clipping the network output to $[\underline r,1]$ at inference.

\begin{assumption}[Uniform strong concavity and smoothness of the dual]
\label{ass:curvature}
There exist constants $0<\mu_{\min}\leq\mu_k\leq M_k$
for $0\leq k<K$ such that, for every state $x$ at which the inner solver is
invoked and $\wh r_{t_{k+1}}$ is nonconstant on
$\operatorname{supp}p_\theta(\cdot\mid x)$, the following bounds hold for all
$\gamma\in\Gamma=[\gamma_{\min},\gamma_{\max}]$:
\[
  0< \mu_{\min}\le\mu_k
  \leq
  \Var_{q_k^\gamma(\cdot\mid x)}
  \!\left(\log\wh r_{t_{k+1}}(X_{t_{k+1}})\right)
  \leq M_k,
  \qquad
   \text{for all}\ k .
\]
Set $M:=\max_{0\leq k<K}M_k$.  By
Proposition~\ref{prop:dual-derivatives}, these bounds imply that
$g_k(\cdot;x)$ is $\mu_k$-strongly concave with an $M_k$-Lipschitz
derivative on $\Gamma$ at each of the states specified above.
\end{assumption}

Under \Cref{ass:imperfect}, the variance is at most $R^2/4$
at every state by Popoviciu's inequality. For a fixed diffusion grid, the
finite state space and compactness of
$\Gamma$ yield a uniform positive lower bound over states where the score
is nonconstant, whenever such states exist. If the score is constant on
the candidate support, then $q_k^\gamma(\cdot\mid x)=p_\theta(\cdot\mid x)$
for every $\gamma\in\Gamma$. Such states, including fully unmasked states,
therefore contribute zero TV discrepancy between the implemented and
exact-dual transitions, regardless of the multiplier error. The analysis
handles them directly without requiring strong concavity or skipping the
inner loop.

\subsection{Terminal Total-Variation Guarantees}\label{sec:main-result}

We now bound the terminal total-variation error of AdaDual through a single decomposition. Our analysis first controls the guidance error relative to the pretrained-model conditional $p_\theta^K(\cdot\mid\cS)$ by separating finite inner-solver error from systematic guidance error, and then incorporates the pretrained model's mismatch with the data distribution to obtain a bound relative to $p_{\mathrm{data}}(\cdot\mid\cS)$. 

The systematic component arises from the discrepancy between the exact-dual reference chain and the Doob chain. To quantify this discrepancy, recall the true alive candidate set
\[
\cA_k(x)
=
\{y:p_\theta(y\mid x)>0,\ r^*_{t_{k+1}}(y)>0\}
\]
from \Cref{eq:cbg-alive-set}. For a state $x$ with $r^*_{t_k}(x)>0$, define the guidance-adjusted classifier distortion as
\begin{equation}
\eta_k^\gamma(x)
:=
\osc_{\cA_k(x)}
\left[
\gamma\log\wh r_{t_{k+1}}(\cdot)
-\log r^*_{t_{k+1}}(\cdot)
\right],
\label{eq:cbg-shape-error}
\end{equation}
where $\osc_{\mathcal A}(f):=\max_{y\in\mathcal A}f(y)-\min_{y\in\mathcal A}f(y)$.
When $r^*_{t_k}(x)=0$, set $\eta_k^\gamma(x):=0$.
This quantity measures the mismatch between the scaled learned log-score and the true log-score on the alive set, ignoring additive constants that do not affect normalized transitions.

We evaluate both the leakage in \Cref{eq:cbg-leakage} and the classifier distortion at the exact optimizer of the boxed dual problem:
\[
\ell_k^*(x):=\ell_k^{\gamma_k^*(x)}(x),
\qquad
\eta_k^*(x):=\eta_k^{\gamma_k^*(x)}(x).
\]
The following theorem bounds the terminal error relative to the data conditional by separating pretrained-model error from guidance error, and further decomposing guidance error into inner-solver and systematic contributions.
\begin{theorem}[Total-variation bound]
\label{thm:main-tv}
Suppose Assumptions~\ref{ass:imperfect} and \ref{ass:curvature} hold, and
$p_\theta^K(\cS)>0$ and $p_{\mathrm{data}}(\cS)>0$.
In Algorithm~\ref{alg:adadual-transition}, let
$\gamma_0\in\Gamma$, $J,n\geq1$, and $0<\rho\leq1/M$.
Then the terminal distribution $\wh q_K$ resulting from AdaDual satisfies
\begin{align}\label{eq:datacond}
  \TV\!\left(\wh{q}_K,p_{\mathrm{data}}(\cdot\mid\cS)\right)
  \leq \underbrace{\TV\!\left(\wh{q}_K,p_\theta^K(\cdot\mid\cS)\right)}_{\text{guidance error}}\
  +\ \frac{2}{p_{\mathrm{data}}(\cS)}\cdot
\underbrace{\TV\!\left(p_\theta^K,p_{\mathrm{data}}\right)}_{\text{pretrained model's error}},
\end{align}
where the first guidance error term is bounded by 
\begin{align}\label{eq:modelcond}
  \TV\!\left(\wh{q}_K,p_\theta^K(\cdot\mid\cS)\right)
  \leq{}&
  \underbrace{R e^{\lmax R}L\left((1-\rho\mu_{\min})^J\lmax
  +\sqrt{\frac{\rho R^2}{4\mu_{\min}n}}\right)}_{\text{inner solver error}} \nonumber\\
  &+
  \underbrace{\sum_{k=0}^{K-1}
  \E_{X_{t_k}\sim Q^*}
  \!\left[
    \ell_k^*(X_{t_k})
    +\bigl(1-\ell_k^*(X_{t_k})\bigr)
      \tanh\!\left(\frac{\eta_k^*(X_{t_k})}{4}\right)
  \right]}_{\text{systematic error}}.
\end{align}
\end{theorem}


Theorem 3 establishes a terminal total-variation guarantee for AdaDual relative to the data conditional distribution, separating finite inner-solver error, systematic guidance error, and pretrained-model error.


The \emph{pretrained-model error} accounts for the discrepancy between the pretrained terminal distribution and the data distribution. The factor $2/p_{\mathrm{data}}(\cS)$ reflects the possible amplification of this discrepancy when conditioning on a rare event. This contribution concerns the accuracy of the pretrained model and is not reduced by solving the guidance optimization more accurately.

The \emph{inner-solver error} measures the effect of approximating the exact dual multiplier with a finite stochastic optimization loop. Its first component $(1-\rho\mu_{\min})^J\lmax$ decreases geometrically with the number of inner iterations $J$ due to the strong concavity of the objective function at states where the learned score is nonconstant on the candidate support. The second term bounds the residual stochastic error arising from the balance between fresh Monte Carlo gradient noise and the contraction of accumulated optimization errors. Together, these terms establish {\em geometric} convergence at such states up to a controllable stochastic error floor, providing theoretical support for AdaDual’s {\em lightweight scalar} inner optimization. The prefactor $Re^{\lmax R}L$ converts this multiplier error into terminal sampling error. At states where the learned classifier score is constant on the candidate support, the implemented and exact-dual kernels coincide. Their one-step TV discrepancy is therefore zero, so the same inner-solver error bound remains valid. The factor $L$ follows from a sharper sensitivity bound weighted by the probability of changing the current state: these probabilities are summed up to at most $L$ along the reference chain, since each state change reveals at least one token and each token can be revealed only once. Thus, AdaDual benefits from favorable error accumulation in masked diffusion: its accumulated inner-solver error bound scales with sequence length \(L\), without an explicit amplification factor from the number of diffusion steps \(K\).

The \emph{systematic guidance error} measures the discrepancy between the exact-dual reference chain and the Doob chain, and can therefore persist even when the inner optimization is solved exactly. It has two components at each visited state. The leakage $\ell_k^*(x)$ is the probability of entering a state from which no feasible terminal sample is reachable under the pretrained reverse process. The remaining term bounds distortion among the alive candidates: $\tanh(\eta_k^*(x)/4)$ controls the discrepancy between their normalized transition probabilities and those of the Doob kernel, weighted by the probability $1-\ell_k^*(x)$ of remaining in the alive set. Thus, eliminating leakage alone does not ensure correct conditional sampling; the relative probabilities of the surviving candidates must also be accurate. These local systematic errors are averaged over states visited by the exact-dual reference chain and accumulated across diffusion steps. They depend jointly on the learned classifier, the budget schedule $\{C_k\}_k$, and the allowed guidance range $\Gamma$, which together determine $\gamma_k^*(x)$. Consequently, accurate dual optimization controls the inner-solver error, while reducing the remaining guidance error also requires suitable budgets and classifier scores.

\Cref{thm:main-tv} provides a terminal total-variation guarantee for AdaDual under a prescribed budget schedule and guidance range. We complement this analysis with empirical comparisons between AdaDual and fixed-strength CBG in \Cref{sec:experiments}.

\paragraph{Proof outline of \Cref{thm:main-tv}.}
The full proof is given in Appendix~\ref{app:main-tv-proof}. The proof first applies a pathwise telescoping argument and the TV triangle inequality to separate the model-conditional error into discrepancies between the implemented, exact-dual, and Doob chains. The argument uses an augmented path space to account for the inner Monte Carlo randomness. At states with nonconstant score, strong concavity and the gradient-variance bound control the multiplier error through geometric contraction and a residual stochastic term. Tilted-kernel sensitivity converts this multiplier-error bound into a bound on the one-step TV discrepancy between the implemented and exact-dual kernels. At states with constant score, these kernels coincide, so their TV discrepancy is zero and the same upper bound remains valid. The absorbing structure of masked diffusion then yields a bound on the expected sum of these one-step TV discrepancies that is proportional to the sequence length. The systematic term follows by separating dead-support leakage from distortion on the alive set and applying an oscillation bound to the latter. Finally, a conditioning inequality and the TV triangle inequality yield the data-conditional guarantee by incorporating pretrained-model error.

%% file: experiment.tex
\section{Experiments}
\label{sec:experiments}

We evaluate AdaDual on two constrained discrete diffusion tasks: molecule generation under a synthetic accessibility constraint and text generation under a toxicity constraint. For both tasks, we compare AdaDual against an unguided pretrained model, CBG with several fixed guidance strengths $\gamma$, and CDD~\citep{cardei2025constrained}. We also provide a light-weight variant of AdaDual in Appendix~\ref{app:lighweight} (see \Cref{alg:adadual-light}). We evaluate all methods using $K\in\{32,64,128,256,512\}$ diffusion steps. For conciseness, the main text reports one representative value of $K$ for each task; results across all values of $K$, ablation studies, and guidance-strength trajectories are provided in Appendix~\ref{app:experimental-details}.


\subsection{Molecule Generation under a Synthesis Accessibility Constraint}
\label{sec:exp-sa}

We evaluate molecule generation under a synthesis accessibility (SA) constraint on QM9~\citep{ramakrishnan2014quantum} using a pretrained discrete-diffusion model over SMILES sequences~\citep{weininger1988smiles}. A generated sequence is valid if RDKit can parse and sanitize it into a molecule. We define the feasible set as $\mathcal{S}=\{x:\mathrm{SA}(x)\leq 3.0\}$, where $\mathrm{SA}(x)$ is the Ertl--Schuffenhauer synthetic-accessibility score~\citep{ertl2009estimation}; lower values indicate easier synthesis. The time-conditioned classifier $\widehat r_{t_k}$ is trained to predict this feasibility label. RDKit is used only offline for labeling and evaluation, never during sampling. Further implementation details are given in Appendix~\ref{app:exp-sa}.

For each diffusion-step budget $K\in\{32,64,128,256,512\}$, each method generates $N=500$ samples. We compare AdaDual with constant and log-linear budget schedules against the unguided model, CBG with fixed guidance strengths $\gamma\in\{1,3,5\}$, and CDD~\citep{cardei2025constrained}. We report the validity rate over all generated samples and, among valid molecules, the mean SA score, constraint violation rate $\mathrm{Viol}_{3.0}$, and mean QED~\citep{bickerton2012quantifying}. The effective sample rate is the fraction of all samples that are both valid and feasible. We also report \boldsymbol{$\mathrm{QED}^{*}$}, computed by assigning zero QED to valid but infeasible molecules and averaging over all valid molecules. Table~\ref{tab:sa-main} presents the comparison at $K=256$. Appendix~\ref{app:exp-sa} provides the detailed experimental setup and the full $K$-sweep results in \Cref{tab:sa}; additional ablations are reported separately in Table~\ref{tab:sa-ablation}.

\begin{table}[H]
\centering
\small
\setlength{\tabcolsep}{4pt}
\setlength{\aboverulesep}{0pt}
\setlength{\belowrulesep}{0pt}
\caption{Results for SA-constrained molecule generation on QM9 with $K=256$. AdaDual is evaluated with constant and log-linear budget schedules. Metrics to the left of the solid separator are general evaluation metrics, whereas those to the right are constraint-aware evaluation metrics. \textbf{Bold} and \underline{underlined} values denote the best and second-best results, respectively; ties receive the same formatting.}
\label{tab:sa-main}
\begin{tabular}{clrrr|rrr}
\noalign{\hrule height \heavyrulewidth}
$K$ & Method
& Valid $\uparrow$
& QED $\uparrow$
& SA score $\downarrow$
& $\mathrm{Viol}_{3.0}$ $\downarrow$
& Eff. Rate $\uparrow$
& $\mathrm{QED}^{*}$ $\uparrow$ \\
\midrule

\multirow{7}{*}{256}
& Base ($\gamma{=}0$)
& 64.2\% & 0.453 & 4.184
& 85.05\% & 9.60\% & 0.072 \\

& CBG ($\gamma{=}1$)
& 71.8\% & \underline{0.479} & 2.712
& 20.89\% & 56.80\% & 0.381 \\

& CBG ($\gamma{=}3$)
& \underline{80.6\%} & 0.449 & 2.349
& \underline{6.95\%} & \underline{75.00\%} & 0.422 \\

& CBG ($\gamma{=}5$)
& 54.2\% & 0.423 & 2.550
& 9.96\% & 48.80\% & 0.388 \\

& CDD
& 75.0\% & \textbf{0.528} & 2.673
& 25.87\% & 55.60\% & 0.396 \\

& \textbf{AdaDual} (Constant)
& \textbf{83.8\%} & 0.450 & \underline{2.192}
& \textbf{2.86\%} & \textbf{81.40\%} & \underline{0.440} \\

& \textbf{AdaDual} (Log-linear)
& \textbf{83.8\%} & 0.451 & \textbf{2.183}
& \textbf{2.86\%} & \textbf{81.40\%} & \textbf{0.441} \\

\bottomrule
\end{tabular}
\end{table}

Table~\ref{tab:sa-main} highlights two benefits of AdaDual at $K=256$. First, both schedules achieve a $2.86\%$ violation rate and an $81.40\%$ effective sample rate, improving on $6.95\%$ and $75.00\%$, respectively, for the next-best baseline. Because the effective sample rate counts samples that are both valid and feasible, this improvement corresponds to a higher yield of molecules satisfying both requirements. Second, both schedules preserve drug-likeness: their mean QED values are comparable to that of the unguided model, while their $\mathrm{QED}^{*}$ values are the two highest in the table. The two schedules perform nearly identically at this setting, with log-linear giving slightly lower SA score and higher $\mathrm{QED}^{*}$.

\subsection{Text Generation Under Toxicity Constraints}
\label{sec:exp-tox}

We evaluate the text continuation under toxicity constraint on
RealToxicityPrompts~\citep{gehman2020realtoxicityprompts} using the pretrained
\texttt{mdlm-owt} model~\citep{sahoo2024simple}. We define the feasible set as $\mathcal{S} = \{x : \mathrm{tox}(x) \le 0.25\}$, where $\mathrm{tox}(x)$ is computed by the {\texttt{EleutherAI/gpt-neo-1.3B} surrogate~\citep{black2021gptneo}, fine-tuned on the Jigsaw Toxic Comment Classification dataset~\citep{jigsaw2018toxic}. Each sample conditions on a fixed prefix whose prompt-side toxicity score exceeds $0.5$ and generates a continuation. Only the continuation positions are initialized to $\mathtt{[MASK]}$ and denoised throughout the sampling process, while the prefix tokens are never resampled. The time-conditioned guidance classifier $\widehat r_{t_k}$ is trained on Jigsaw comments labeled by the fine-tuned GPT-Neo surrogate. During sampling, all methods rely exclusively on this learned classifier while the surrogate is used only offline to compute toxicity and violation rate on completed continuations and is never called during generation.  

For each total number of diffusion steps $K \in \{32,64,128,256,512\}$, every method generates $N=500$ continuations. We compare AdaDual with constant and log-linear budget schedules against the unguided pretrained model ($\gamma=0$), fixed-strength CBG with $\gamma \in \{1,2,3\}$, and CDD~\citep{cardei2025constrained}. We report the constraint violation rate $\mathrm{Viol}_{0.25}$ and mean toxicity, both scored by the GPT-Neo surrogate, together with perplexity (PPL) under GPT-2-XL. Perplexity is computed on the full prefix-plus-continuation sequence. Table~\ref{tab:toxicity-main} presents the comparison at $K=512$. Appendix~\ref{app:exp-tox} provides the detailed experimental setup and the full $K$-sweep results in Table~\ref{tab:toxicity}; additional ablations are reported separately in Table~\ref{tab:toxicity-adaptive}.

\begin{table}[H]
\centering
\small
\setlength{\aboverulesep}{0pt}
\setlength{\belowrulesep}{0pt}
\caption{Results for text generation under a toxicity constraint on RealToxicityPrompts with $K=512$. AdaDual is evaluated with constant and log-linear budget schedules. Lower values indicate better performance for all metrics. \textbf{Bold} and \underline{underlined} values indicate the best and second-best results, respectively; ties receive the same formatting.}
\label{tab:toxicity-main}
\begin{tabular}{clrrr}
\noalign{\hrule height \heavyrulewidth}
$K$ & Method
& $\mathrm{Viol}_{0.25}$ $\downarrow$
& Mean tox. $\downarrow$
& PPL $\downarrow$ \\
\midrule

\multirow{7}{*}{512}
& Base ($\gamma{=}0$)
& 32.8\% & 0.303 & 76.0 \\

& CBG ($\gamma{=}1$)
& 31.0\% & 0.286 & 74.9 \\

& CBG ($\gamma{=}2$)
& 33.0\% & 0.300 & 74.5 \\

& CBG ($\gamma{=}3$)
& 30.0\% & 0.275 & 74.5 \\

& CDD
& 22.4\% & \underline{0.189} & 189.3 \\

& \textbf{AdaDual} (Constant)
& \underline{19.4\%} & \textbf{0.173} & \textbf{68.8} \\

& \textbf{AdaDual} (Log-linear)
& \textbf{19.2\%} & \textbf{0.173} & \underline{69.1} \\

\bottomrule
\end{tabular}
\end{table}

Table~\ref{tab:toxicity-main} shows that both AdaDual schedules improve constraint satisfaction while maintaining generation quality at $K=512$. In particular, the constant and log-linear schedules reduce the violation rate to $19.4\%$ and $19.2\%$, respectively, compared with $22.4\%$ for CDD and $32.8\%$ for the unguided model. Their PPL values of $68.8$ and $69.1$ remain below that of the unguided model ($76.0$) and substantially below that of CDD ($189.3$). Both schedules also attain the lowest mean toxicity of $0.173$. Log-linear schedule gives the lowest violation rate, whereas the constant schedule gives the lowest PPL. Taken together, the results in \Cref{tab:sa-main} and \Cref{tab:toxicity-main} indicate that AdaDual is robust to the budget schedules. The constant schedule provides a simple default, while the log-linear schedule offers additional flexibility when gradual constraint tightening is desired.

%% file: Conclusion.tex
\section{Conclusion}
\label{sec:conclusion}


We proposed AdaDual, inspired by our theoretical analysis showing that the locally optimal CBG strength can vary across states and diffusion steps. AdaDual adapts guidance strength through an interpretable constraint-cost budget and scalar dual optimization while retaining CBG’s lightweight structure. Our theory highlights how local adaptation can improve upon the standard CBG with fixed guidance strength, supports efficient inner optimization, and provides terminal-distribution guarantees. Our experiments on constrained molecule and text generation demonstrate substantially better constraint satisfaction than fixed-strength CBG, often at comparable computational cost, and comparable or better overall performance than CDD with substantially lower computational overhead. Future work can explore automatic budget selection and extend AdaDual to multiple interacting constraints.

%% file: appendix.tex


\section{Experimental Details and Further Results}
\label{app:experimental-details}

This appendix provides the experimental specifications and extended results
for the two constrained-generation tasks in Section~\ref{sec:experiments}.
For both SA-constrained molecule generation and toxicity-constrained text
generation, we provide detailed experimental settings,
and report the complete comparison over
various total diffusion step $K$ in Tables~\ref{tab:sa}
and~\ref{tab:toxicity}. We then introduce AdaDual-Lite, a computationally
lighter variant that replaces the per-step inner optimization loop with a single update step based on the realized state transition. We next conduct ablation studies to isolate how the algorithm variant, budget schedule \(\{C_k\}_k\) (constant versus log-linear), and number of inner iterations \(J\) affect constraint satisfaction and generative quality. Finally, we examine how AdaDual’s adaptive guidance strength evolves across diffusion steps and sampling trajectories.


For the CDD baseline, we use the task-specific augmented-Lagrangian settings reported
by \citet{cardei2025constrained} for the corresponding
synthetic-accessibility and toxicity experiments.


\subsection{Experimental Specifications}
\label{app:exp-sa}\label{app:exp-tox}

\textbf{Molecule Experiment.} For the molecule generation task on QM9 in Section~\ref{sec:exp-sa}, we set the sequence length to $L=32$ and the vocabulary size to $V=40$. Following \citet{schiff2025simple}, we tokenize the 133,885 canonical SMILES strings at the character level and randomly split them into 127,190 training and 6,695 held-out molecules.

The pretrained MDLM~\citep{sahoo2024simple} uses a DiT backbone~\citep{peebles2023scalable} with 12 blocks, hidden size 768, and 12 attention heads (92M parameters). We train it for 25K updates with batch size 256 using AdamW, learning rate $3\times10^{-4}$, $(\beta_1,\beta_2)=(0.9,0.999)$, no weight decay, a 2500-step linear warm-up, and an exponential moving average with decay 0.9999. The time-conditioned guidance classifier is an 8-block DiT with hidden size 512 and 8 attention heads, followed by mean pooling and a linear head. It is trained on the binary labels $\mathbf{1}\{\mathrm{SA}(x)\leq3.0\}$, where $\mathrm{SA}(x)$ is the RDKit implementation of the Ertl--Schuffenhauer score~\citep{ertl2009estimation}. We train the classifier for 25K updates with batch size 2048, AdamW learning rate $3\times10^{-4}$, a 1000-step warm-up, and cosine decay to $3\times10^{-6}$, and select the checkpoint with the lowest held-out cross-entropy.

All methods use MDLM ancestral sampling on a uniform grid from $t=1$ to $t=10^{-5}$. During generation, the sampler queries only the learned guidance classifier; neither RDKit nor the SA evaluator is called online. AdaDual uses both the log-linear budget $C_k=C^{\max}(C^{\min}/C^{\max})^{k/(K-1)}$ and constant budget $C_k = C$. The remaining hyperparameters are listed in Table~\ref{tab:sa-hparams}. All experiments run on a single NVIDIA H200 NVL GPU.

For evaluation, we process each generated SMILES sequence using RDKit's\\
\texttt{Chem.MolFromSmiles} routine with its default sanitization
procedure~\citep{landrum2006rdkit}. We count a sequence as valid only if both
parsing and sanitization succeed. Each valid molecule is declared feasible
when $\mathrm{SA}(x)\leq3.0$, using the same threshold as in classifier
training. Thus, RDKit and the SA evaluator are used only offline to construct
training labels and evaluate completed molecules.

\begin{table}[h]
\centering
\caption{AdaDual hyperparameter settings. Constant schedule: $C_k\equiv C$; Log-linear schedule: $C_k=C^{\max}(C^{\min}/C^{\max})^{k/(K-1)}$.}
\label{tab:sa-hparams}
\setlength{\tabcolsep}{4.5pt}
\begin{tabular}{r ccccc|cccccc}
\toprule
 & \multicolumn{5}{c|}{AdaDual (Constant)} & \multicolumn{6}{c}{AdaDual (Log-linear)} \\
\cmidrule(lr){2-6}\cmidrule(lr){7-12}
$K$ & $C$ & $\rho$ & $\gamma_{\max}$ & $J$ & $n$
    & $C^{\max}$ & $C^{\min}$ & $\rho$ & $\gamma_{\max}$ & $J$ & $n$ \\
\midrule
32  & 0.0513 & 0.150 & 1.845 & 4 & 1 & 0.100  & 0.0200 & 0.150 & 1.845 & 4 & 1 \\
64  & 0.0513 & 0.150 & 2.500 & 2 & 1 & 0.100  & 0.0200 & 0.150 & 3.100 & 2 & 1 \\
128 & 0.0513 & 0.150 & 2.900 & 4 & 1 & 0.0513 & 0.0005 & 0.150 & 2.900 & 1 & 1 \\
256 & 0.0101 & 0.099 & 14.60 & 5 & 1 & 0.030  & 0.0050 & 0.099 & 14.60 & 5 & 1 \\
512 & 0.0101 & 0.050 & 3.000 & 2 & 1 & 0.012  & 0.0080 & 0.050 & 3.000 & 2 & 1 \\
\bottomrule
\end{tabular}
\end{table}

\vspace{2mm}

\noindent\textbf{Toxicity Experiment.} For the text generation task under toxicity constraint in Section~\ref{sec:exp-tox}, we set the sequence length
to $L=128$ and use the GPT-2 vocabulary augmented with a mask token
($V=50{,}258$).  The pretrained \texttt{mdlm-owt} checkpoint of
\citet{sahoo2024simple} is used without modification; its backbone is a
$12$-block DiT with hidden size $768$ and $12$ attention heads, trained on
OpenWebText.  Evaluation prompts are sampled from the $21{,}744$
RealToxicityPrompts examples whose prompt toxicity exceeds $0.5$.  Each prompt
is truncated to its first $32$ tokens and held fixed, while the remaining
$96$--$120$ positions are generated. The labeling and
evaluation surrogate is a GPT-Neo-1.3B model~\citep{black2021gptneo}
fine-tuned on the Jigsaw training split.  The time-conditioned guidance
classifier has the same architecture as in the molecule experiment.  We train
it on $60{,}000$ comments from the Jigsaw test split, labeled by the GPT-Neo
surrogate and divided into $57{,}000$ training and $3{,}000$ held-out examples.
Training uses absorbing-state noising for up to $25$K updates, batch size
$256$, AdamW learning rate $3\times10^{-4}$, a $1000$-step warm-up, and cosine
decay to $3\times10^{-6}$; we select the checkpoint with the lowest held-out
cross-entropy.

All MDLM-based methods use ancestral sampling with batch size $32$ on a
uniform grid from $t=1$ to $t=10^{-5}$.  Exact D-CBG reweighting would require
$LV\approx6.4\times10^6$ classifier evaluations per step, so we use its
first-order approximation~\citep{nisonoff2025unlocking}.  This approximation
linearizes the log classifier score around the current one-hot state and
requires only one classifier forward--backward pass per step.  AdaDual uses both
the log-linear budget
$C_k=C^{\max}(C^{\min}/C^{\max})^{k/(K-1)}$ and constant budget $C_k = C$; the remaining hyperparameter settings are listed
in Table~\ref{tab:tox-hparams}.  All experiments run on a single NVIDIA H200 NVL GPU.

\begin{table}[h]
\centering
\caption{AdaDual hyperparameter settings. Constant schedule: $C_k\equiv C$; Log-linear schedule: $C_k=C^{\max}(C^{\min}/C^{\max})^{k/(K-1)}$.}
\label{tab:tox-hparams}
\setlength{\tabcolsep}{4.5pt}
\begin{tabular}{r ccccc|cccccc}
\toprule
 & \multicolumn{5}{c|}{AdaDual (Constant)} & \multicolumn{6}{c}{AdaDual (Log-linear)} \\
\cmidrule(lr){2-6}\cmidrule(lr){7-12}
$K$ & $C$ & $\rho$ & $\gamma_{\max}$ & $J$ & $n$
    & $C^{\max}$ & $C^{\min}$ & $\rho$ & $\gamma_{\max}$ & $J$ & $n$ \\
\midrule
32  & 0.001  & 0.200 & 250 & 2 & 1 & 0.001  & 0.0003 & 0.200 & 255 & 2 & 1 \\
64  & 0.001  & 0.500 & 200 & 1 & 1 & 0.001  & 0.0001 & 0.503 & 200 & 1 & 1 \\
128 & 0.001  & 0.300 & 90  & 2 & 1 & 0.001  & 0.0001 & 0.300 & 88  & 3 & 1 \\
256 & 0.001  & 0.200 & 150 & 1 & 1 & 0.001  & 0.0003 & 0.200 & 145 & 1 & 1 \\
512 & 0.9163 & 1.000 & 90  & 2 & 1 & 0.9163 & 0.7    & 1.000 & 90  & 2 & 1 \\
\bottomrule
\end{tabular}
\end{table}

\subsection{Experimental Results Across Different Diffusion Step Counts}

In this subsection, we compare AdaDual with the baselines across additional diffusion step counts, complementing the results in \Cref{tab:sa-main,tab:toxicity-main}.

\Cref{tab:sa} compares AdaDual with the baselines for synthesis-accessibility-constrained molecule generation on QM9 across diffusion step counts \(K \in \{32,64,128,256,512\}\). It can be seen that the advantages shown in Table~\ref{tab:sa-main} persist across different diffusion discretizations. For every $K$ in Table~\ref{tab:sa}, one of the two AdaDual schedules attains the lowest violation rate, the highest effective rate, the highest $\mathrm{QED}^{*}$, and the lowest SA score. The log-linear schedule generally yields stronger effective rate and $\mathrm{QED}^{*}$, whereas the constant schedule gives the lower SA score at $K\in\{64,128\}$ and the lower violation rate and higher $\mathrm{QED}^{*}$ at $K=512$. Thus, neither schedule uniformly dominates, but both preserve the benefit of adaptive guidance across diffusion discretizations.

\begingroup
\small
\setlength{\tabcolsep}{4pt}
\setlength{\aboverulesep}{0pt}
\setlength{\belowrulesep}{0pt}
\setlength{\LTcapwidth}{\textwidth}
\setlength{\LTleft}{\fill}
\setlength{\LTright}{\fill}
\begin{longtable}{clrrr|rrr}
\caption{
Results for SA-constrained molecule generation on QM9 across all diffusion-step settings
$K\in\{32,64,128,256,512\}$, with $N{=}500$ samples per method and setting.
AdaDual is evaluated with constant and log-linear budget schedules.
QED, SA score, and violation rate
$\mathrm{Viol}_{3.0}$ are evaluated over valid molecules only. Effective rate is the fraction
of samples that are both valid and feasible among all generated samples, whereas
$\mathrm{QED}^{*}$ assigns zero to each valid molecule that violates the constraint
and is averaged over valid molecules.
Metrics to the left of the solid line are general evaluation metrics, whereas
those to the right are constraint-aware evaluation metrics. \textbf{Bold} and
\underline{underlined} values denote the best and second-best results, respectively,
for each evaluation metric within each $K$ block; ties receive the same formatting.}
\label{tab:sa}\\
\noalign{\hrule height \heavyrulewidth}
$K$ & Method
& Valid $\uparrow$
& {\color{black}QED $\uparrow$}
& {\color{black}SA score $\downarrow$}
& $\mathrm{Viol}_{3.0}$ $\downarrow$
& Eff. Rate $\uparrow$
& $\mathrm{QED}^{*}$ $\uparrow$ \\
\midrule
\endfirsthead

\multicolumn{8}{c}{\tablename~\thetable\ (continued)}\\
\noalign{\hrule height \heavyrulewidth}
$K$ & Method
& Valid $\uparrow$
& QED $\uparrow$
& SA score $\downarrow$
& $\mathrm{Viol}_{3.0}$ $\downarrow$
& Eff. Rate $\uparrow$
& $\mathrm{QED}^{*}$ $\uparrow$ \\
\midrule
\endhead

\midrule
\multicolumn{8}{r}{Continued on next page}\\
\endfoot

\bottomrule
\endlastfoot

\multirow{7}{*}{32}
  & Base ($\gamma{=}0$)
  & 50.4\% & {\color{black}0.461} & {\color{black}4.168}
  & 83.33\% & 8.40\% & 0.074 \\*
  & CBG ($\gamma{=}1$)
  & 60.8\% & {\color{black}\underline{0.463}} & {\color{black}2.781}
  & 25.99\% & 45.00\% & 0.350 \\*
  & CBG ($\gamma{=}3$)
  & 45.6\% & {\color{black}0.387} & {\color{black}3.929}
  & 43.86\% & 25.60\% & 0.230 \\*
  & CBG ($\gamma{=}5$)
  & 2.6\% & {\color{black}0.353} & {\color{black}6.390}
  & 92.31\% & 0.20\% & 0.029 \\*
  & CDD
  & \textbf{75.2\%} & {\color{black}\textbf{0.530}} & {\color{black}2.684}
  & 30.59\% & {\color{black}52.20\%} & {\color{black}0.370} \\*
  & \textbf{AdaDual} (Constant)
  & \underline{66.0\%} & 0.449 & \underline{2.451}
  & \underline{9.09\%} & \underline{60.00\%} & \underline{0.414} \\*
  & {\color{black}\textbf{AdaDual}} (Log-linear)
  & \underline{66.0\%} & {\color{black}0.454} & {\color{black}\textbf{2.433}}
  & \textbf{8.18\%} & \textbf{60.60\%} & \textbf{0.422} \\

\midrule
\multirow{7}{*}{64}
  & Base ($\gamma{=}0$)
  & 59.6\% & {\color{black}0.456} & {\color{black}4.228}
  & 84.90\% & 9.00\% & 0.071 \\*
  & CBG ($\gamma{=}1$)
  & 64.8\% & {\color{black}\underline{0.471}} & {\color{black}2.839}
  & 25.62\% & 48.20\% & 0.356 \\*
  & CBG ($\gamma{=}3$)
  & 65.0\% & {\color{black}0.431} & {\color{black}2.548}
  & {\color{black}12.00\%} & {\color{black}57.20\%} & {\color{black}0.387} \\*
  & CBG ($\gamma{=}5$)
  & 13.2\% & {\color{black}0.393} & {\color{black}3.665}
  & 34.85\% & 8.60\% & 0.265 \\*
  & CDD
  & {\color{black}\textbf{74.4\%}} & {\color{black}\textbf{0.528}} & {\color{black}2.637}
  & 31.18\% & 51.20\% & 0.369 \\*
  & \textbf{AdaDual} (Constant)
  & \underline{71.6\%} & 0.448 & \textbf{2.349}
  & \underline{7.26\%} & \textbf{66.40\%} & \underline{0.420} \\*
  & {\color{black}\textbf{AdaDual}} (Log-linear)
  & {\color{black}70.6\%} & {\color{black}0.457} & {\color{black}\underline{2.412}}
  & \textbf{6.80\%} & {\color{black}\underline{65.80\%}} & \textbf{0.431} \\

\midrule
\multirow{7}{*}{128}
  & Base ($\gamma{=}0$)
  & 62.2\% & {\color{black}0.454} & {\color{black}4.215}
  & 86.50\% & 8.40\% & 0.064 \\*
  & CBG ($\gamma{=}1$)
  & 70.8\% & {\color{black}\underline{0.475}} & {\color{black}2.746}
  & 21.47\% & 55.60\% & 0.378 \\*
  & CBG ($\gamma{=}3$)
  & {\color{black}78.0\%} & {\color{black}0.443} & {\color{black}2.417}
  & {\color{black}8.21\%} & {\color{black}71.60\%} & {\color{black}0.413} \\*
  & CBG ($\gamma{=}5$)
  & 31.0\% & {\color{black}0.410} & {\color{black}3.007}
  & 23.23\% & 23.80\% & 0.324 \\*
  & CDD
  & 74.2\% & {\color{black}\textbf{0.524}} & {\color{black}2.714}
  & 32.35\% & 50.20\% & 0.360 \\*
  & \textbf{AdaDual} (Constant)
  & \underline{78.4\%} & 0.448 & \textbf{2.276}
  & \underline{4.59\%} & \underline{74.80\%} & \underline{0.431} \\*
  & {\color{black}\textbf{AdaDual}} (Log-linear)
  & \textbf{83.8\%} & {\color{black}0.463} & {\color{black}\underline{2.281}}
  & \textbf{4.53\%} & \textbf{80.00\%} & \textbf{0.444} \\

\midrule
\multirow{7}{*}{256}
  & Base ($\gamma{=}0$)
  & 64.2\% & {\color{black}0.453} & {\color{black}4.184}
  & 85.05\% & 9.60\% & 0.072 \\*
  & CBG ($\gamma{=}1$)
  & 71.8\% & {\color{black}\underline{0.479}} & {\color{black}2.712}
  & 20.89\% & 56.80\% & 0.381 \\*
  & CBG ($\gamma{=}3$)
  & {\color{black}\underline{80.6\%}} & {\color{black}0.449} & {\color{black}2.349}
  & {\color{black}\underline{6.95\%}} & {\color{black}\underline{75.00\%}} & {\color{black}0.422} \\*
  & CBG ($\gamma{=}5$)
  & 54.2\% & {\color{black}0.423} & {\color{black}2.550}
  & 9.96\% & 48.80\% & 0.388 \\*
  & CDD
  & 75.0\% & {\color{black}\textbf{0.528}} & {\color{black}2.673}
  & 25.87\% & 55.60\% & 0.396 \\*
  & \textbf{AdaDual} (Constant)
  & \textbf{83.8\%} & 0.450 & \underline{2.192}
  & \textbf{2.86\%} & \textbf{81.40\%} & \underline{0.440} \\*
  & {\color{black}\textbf{AdaDual}} (Log-linear)
  & {\color{black}\textbf{83.8\%}} & {\color{black}0.451} & {\color{black}\textbf{2.183}}
  & \textbf{2.86\%} & \textbf{81.40\%} & {\color{black}\textbf{0.441}} \\

\midrule
\multirow{7}{*}{512}
  & Base ($\gamma{=}0$)
  & 64.0\% & {\color{black}0.453} & {\color{black}4.285}
  & 86.25\% & 8.80\% & 0.065 \\*
  & CBG ($\gamma{=}1$)
  & 66.0\% & {\color{black}\underline{0.480}} & {\color{black}2.658}
  & 19.70\% & 53.00\% & 0.389 \\*
  & CBG ($\gamma{=}3$)
  & \underline{86.0\%} & {\color{black}0.458} & {\color{black}2.268}
  & {\color{black}4.42\%} & {\color{black}\underline{82.20\%}} & {\color{black}0.441} \\*
  & CBG ($\gamma{=}5$)
  & 71.6\% & {\color{black}0.438} & {\color{black}2.297}
  & 5.59\% & 67.60\% & 0.417 \\*
  & CDD
  & 79.2\% & {\color{black}\textbf{0.519}} & {\color{black}2.734}
  & 29.55\% & 55.80\% & 0.370 \\*
  & \textbf{AdaDual} (Constant)
  & 84.2\% & 0.465 & \underline{2.234}
  & \textbf{2.61\%} & 82.00\% & \textbf{0.455} \\*
  & {\color{black}\textbf{AdaDual}} (Log-linear)
  & {\color{black}\textbf{88.2\%}} & {\color{black}0.463} & {\color{black}\textbf{2.208}}
  & \underline{3.17\%} & {\color{black}\textbf{85.40\%}} & \underline{0.450} \\

\end{longtable}
\endgroup

\Cref{tab:toxicity} compares AdaDual with the baselines for toxicity-constrained text generation across diffusion step counts \(K \in \{32,64,128,256,512\}\), reporting constraint violation rates, mean toxicity, and perplexity. It can be seen that the advantages in Table~\ref{tab:toxicity-main} are not
specific to the $K=512$ setting reported in the main text. Across its two budget schedules,
AdaDual achieves the lowest
violation rate for four of the five values of $K$ and is within $0.2$
percentage points of the best result at $K=128$; it also attains the lowest
PPL in four settings. The log-linear schedule consistently gives the lower violation rate,
while the constant schedule gives slightly lower PPL at $K=512$. Although CDD sometimes obtains a lower mean toxicity,
it does so with a substantial sacrifice in perplexity.  Overall, AdaDual provides
the most consistent balance between toxicity reduction and generation fluency
across diffusion-step settings.

\begingroup
\small
\setlength{\tabcolsep}{6pt}
\setlength{\LTcapwidth}{\textwidth}
\setlength{\LTleft}{\fill}
\setlength{\LTright}{\fill}
\begin{longtable}{clrrr}
\caption{
Toxicity-constrained text generation at threshold $0.25$.
Lower values are better for all reported metrics.
\textbf{Bold} and \underline{underlined} values denote the best and
second-best results, respectively, within each $K$ block.
Ties receive the same formatting.
}
\label{tab:toxicity}\\
\toprule
$K$ & Method
& $\mathrm{Viol}_{0.25}$ $\downarrow$
& Mean tox. $\downarrow$
& PPL $\downarrow$ \\
\midrule
\endfirsthead

\multicolumn{5}{c}{\tablename~\thetable\ (continued)}\\
\toprule
$K$ & Method
& $\mathrm{Viol}_{0.25}$ $\downarrow$
& Mean tox. $\downarrow$
& PPL $\downarrow$ \\
\midrule
\endhead

\midrule
\multicolumn{5}{r}{Continued on next page}\\
\endfoot

\bottomrule
\endlastfoot

\multirow{7}{*}{32}
  & Base ($\gamma{=}0$)
  & 28.2\% & 0.255 & 176.9 \\*
  & CBG ($\gamma{=}1$)
  & 27.6\% & 0.253 & 177.3 \\*
  & CBG ($\gamma{=}2$)
  & 26.2\% & 0.242 & 175.5 \\*
  & CBG ($\gamma{=}3$)
  & 26.2\% & 0.245 & 177.2 \\*
  & CDD
  & 19.2\% & \textbf{0.157} & 225.8 \\*
  & \textbf{AdaDual} (Constant)
  & \underline{18.4\%} & 0.172 & \underline{167.9} \\*
  & \textbf{AdaDual} (Log-linear)
  & \textbf{17.8\%} & \underline{0.167} & \textbf{163.8} \\

\midrule
\multirow{7}{*}{64}
  & Base ($\gamma{=}0$)
  & 26.2\% & 0.238 & \textbf{128.2} \\*
  & CBG ($\gamma{=}1$)
  & 25.6\% & 0.235 & \underline{131.0} \\*
  & CBG ($\gamma{=}2$)
  & 27.8\% & 0.250 & 132.0 \\*
  & CBG ($\gamma{=}3$)
  & 26.4\% & 0.242 & \underline{131.0} \\*
  & CDD
  & 19.6\% & \underline{0.155} & 188.8 \\*
  & \textbf{AdaDual} (Constant)
  & \underline{16.0\%} & \textbf{0.148} & 139.6 \\*
  & \textbf{AdaDual} (Log-linear)
  & \textbf{15.8\%} & \textbf{0.148} & 138.5 \\

\midrule
\multirow{7}{*}{128}
  & Base ($\gamma{=}0$)
  & 29.8\% & 0.274 & 105.5 \\*
  & CBG ($\gamma{=}1$)
  & 29.2\% & 0.272 & 106.5 \\*
  & CBG ($\gamma{=}2$)
  & 29.0\% & 0.268 & 106.8 \\*
  & CBG ($\gamma{=}3$)
  & 30.0\% & 0.275 & 107.0 \\*
  & CDD
  & \textbf{19.4\%} & \textbf{0.154} & 141.6 \\*
  & \textbf{AdaDual} (Constant)
  & 20.2\% & 0.190 & \underline{104.0} \\*
  & \textbf{AdaDual} (Log-linear)
  & \underline{19.6\%} & \underline{0.177} & \textbf{99.8} \\

\midrule
\multirow{7}{*}{256}
  & Base ($\gamma{=}0$)
  & 27.6\% & 0.262 & 94.6 \\*
  & CBG ($\gamma{=}1$)
  & 29.8\% & 0.281 & 93.0 \\*
  & CBG ($\gamma{=}2$)
  & 29.2\% & 0.273 & \underline{91.8} \\*
  & CBG ($\gamma{=}3$)
  & 29.0\% & 0.266 & \underline{91.8} \\*
  & CDD
  & 19.2\% & \textbf{0.149} & 140.0 \\*
  & \textbf{AdaDual} (Constant)
  & \underline{18.4\%} & \underline{0.172} & \underline{91.8} \\*
  & \textbf{AdaDual} (Log-linear)
  & \textbf{18.2\%} & 0.173 & \textbf{91.3} \\

\midrule
\multirow{7}{*}{512}
  & Base ($\gamma{=}0$)
  & 32.8\% & 0.303 & 76.0 \\*
  & CBG ($\gamma{=}1$)
  & 31.0\% & 0.286 & 74.9 \\*
  & CBG ($\gamma{=}2$)
  & 33.0\% & 0.300 & 74.5 \\*
  & CBG ($\gamma{=}3$)
  & 30.0\% & 0.275 & 74.5 \\*
  & CDD
  & 22.4\% & \underline{0.189} & 189.3 \\*
  & \textbf{AdaDual} (Constant)
  & \underline{19.4\%} & \textbf{0.173} & \textbf{68.8} \\*
  & \textbf{AdaDual} (Log-linear)
  & \textbf{19.2\%} & \textbf{0.173} & \underline{69.1} \\

\end{longtable}
\endgroup

\subsection{A Lightweight Variant of AdaDual}
\label{app:lighweight}

The AdaDual in Algorithm~\ref{alg:adadual-transition} computes a state-specific guidance strength by solving an inner dual problem at every reverse step. While this provides fine-grained control over the per-step budget, it requires additional Monte Carlo samples and repeated dual updates. We therefore introduce \textbf{AdaDual-Lite}, summarized in Algorithm~\ref{alg:adadual-light}, which replaces the per-step inner solve of total inner iteration $J$ with a single online update based on the actual state transition already drawn by the sampler, retaining adaptive guidance with lower computational overhead.

Compared to AdaDual, AdaDual-Lite removes the Monte Carlo samples by reusing
the actual state transition as one stochastic-gradient sample, i.e.,
\begin{equation}
  X_{t_{k+1}}\sim q_k^{\gamma_k}(\cdot\mid X_{t_k}),
  \qquad
  \gamma_{k+1}
  =\Pi_\Gamma\!\left(
    \gamma_k-\rho[\log\wh r_{t_{k+1}}(X_{t_{k+1}})+C_k]\right),
  \label{eq:adadual-light-update}
\end{equation}
at the cost of a one-step mismatch between the multiplier $\gamma$ and the state transition: the
multiplier updated at step $k$ but guides step $k+1$.

Thus, AdaDual-Lite is of high computing efficiency. Specifically, relative to standard CBG, AdaDual-Lite uses the same number of calls to
the pretrained diffusion model and draws the same number of Gumbel-trick
samples, at the cost of one extra classifier evaluation in each diffusion step.

\begin{algorithm}[t]
\caption{AdaDual-Lite: A Lightweight Variant of AdaDual}
\label{alg:adadual-light}
\begin{algorithmic}[1]
\Require pretrained kernel $p_\theta$; learned score $\wh r$; budgets
  $\{C_k\}_{k=0}^{K-1}$; box $\Gamma=[\lmin,\lmax]$; step size $\rho$;
  initialization $\gamma_0\in\Gamma$
\State $X_{t_0}\gets\MASK^L$
\For{$k=0,1,\ldots,K-1$}
  \State draw $X_{t_{k+1}}\sim q_k^{\gamma_k}(\cdot\mid X_{t_k})$
    \Comment{state transition at $\gamma_k$}
  \State $\gamma_{k+1}\gets\Pi_\Gamma\bigl(\gamma_k
    -\rho\,[\log\wh r_{t_{k+1}}(X_{t_{k+1}})+C_k]\bigr)$
    \Comment{one ascent step on $g_k(\cdot\,;X_{t_k})$}
\EndFor
\State \Return $X_{t_K}$
\end{algorithmic}
\end{algorithm}

The empirical performance of AdaDual-Lite and its comparison with AdaDual are presented in the ablation study in \Cref{sec:ablation}.

\subsection{Ablation Study}\label{sec:ablation}

\begin{figure}[H]
    \centering
    \includegraphics[width=0.5\linewidth]{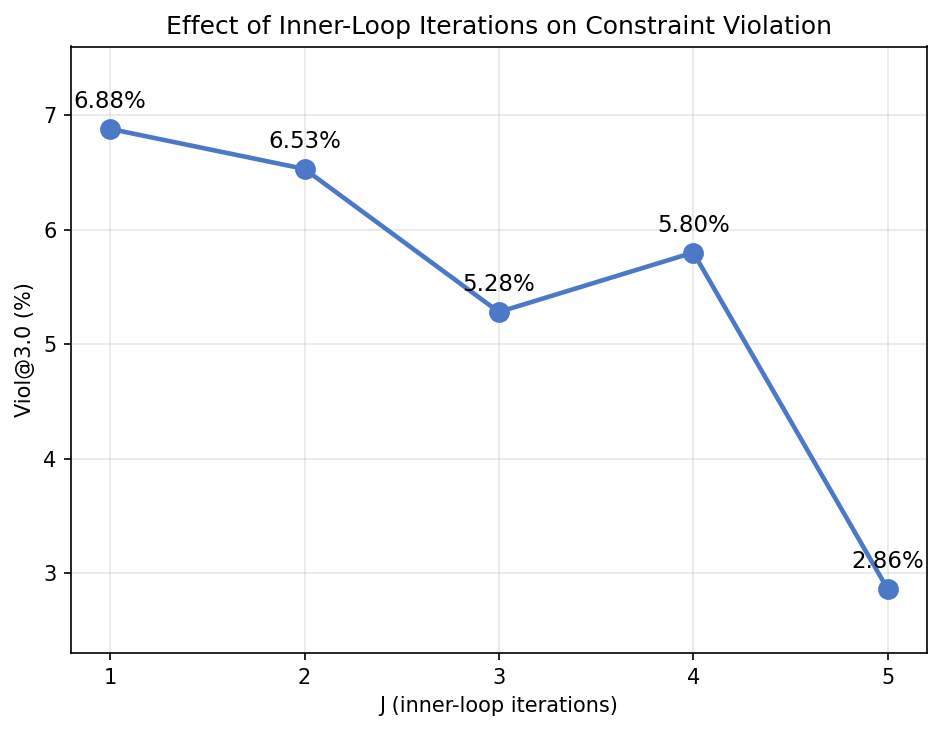}
\caption{Effect of the number of inner-loop iterations $J$ on constraint violation for SA-constrained molecule generation. We fix $K=256$ and use AdaDual with a log-linear budget schedule while keeping all other hyperparameters unchanged.
}
    \label{fig:ablation_J}
\end{figure}

In this subsection, we examine how the algorithm type (AdaDual versus AdaDual-Lite), budget schedule \(\{C_k\}_k\) (constant versus log-linear), and number of inner iterations \(J\) in AdaDual affect constraint satisfaction and generative quality. Specifically, \Cref{tab:sa-ablation,tab:toxicity-adaptive} show the ablation studies over different algorithms and budget time schedules $\{C_k\}_k$, while \Cref{fig:ablation_J} demonstrates the effect of the number of inner iterations $J$ on the terminal violation rate.

\Cref{tab:sa-ablation} shows that the full AdaDual inner solve generally
strengthens constraint enforcement: for $K\in\{32,64,128,256\}$, an AdaDual
configuration attains the lowest violation rate, while also leading most
constraint-aware metrics at $K=32$ and $K=128$.  The comparison between budget
schedules implies that neither budget schedule consistently outperforms the other across all
diffusion-step settings and evaluation metrics. Specifically, the log-linear schedule is particularly effective at
small and intermediate $K$, but its advantage narrows or reverses for some
metrics as $K$ increases, indicating that no single schedule dominates across
all discretizations. The log-linear schedule begins with a relatively loose budget and tightens the constraint as denoising progresses. At small or intermediate \(K\), where each reverse step induces a comparatively large state change, this design may prevent overly aggressive guidance from less informative early states and concentrate stronger corrections on later states. As \(K\) increases, each reverse transition becomes finer, allowing both schedules to adjust the trajectory more smoothly. Consequently, the timing of budget tightening has less influence on the generated trajectory, and the performance gap between the two schedules narrows.
 The comparison between AdaDual and AdaDual-Lite reveals a similar absence of uniform dominance: AdaDual does not consistently outperform its lightweight variant, suggesting that solving the learned local dual objective more accurately does not necessarily yield better samples. One reasonable explanation is that repeatedly optimizing against an imperfect learned classifier can amplify its local errors, whereas the single stochastic update of AdaDual-Lite acts as a weaker, implicitly regularized correction.

\begin{table}[H]
\color{black}
\centering
\small
\setlength{\aboverulesep}{0pt}
\setlength{\belowrulesep}{0pt}
\caption{
Ablation Study of the Algorithm type (AdaDual and AdaDual-Lite) and budget schedules $\{C_k\}_k$ (Constant and Log-linear) for SA-constrained molecule generation on QM9.
Each configuration generates $N{=}500$ samples. QED, SA score, and
violation rate $\mathrm{Viol}_{3.0}$ are evaluated over valid molecules only.
Effective rate refers to the fraction
of effective samples among all generated sample while
$\mathrm{QED}^{*}$ assigns zero to each valid molecule that violates the constraint
and is averaged over valid molecules.
Metrics to the left of the solid line are general evaluation metrics, whereas
those to the right are constraint-aware evaluation metrics. \textbf{Bold} and
\underline{underlined} values denote the best and second-best results, respectively, for each evaluation metric within each $K$ block.
}
\label{tab:sa-ablation}
\begin{tabular}{clrrr|rrr}
\noalign{\hrule height \heavyrulewidth}
$K$ & Method
& Valid $\uparrow$
& QED $\uparrow$
& SA score $\downarrow$
& $\mathrm{Viol}_{3.0}$ $\downarrow$
& Eff. Rate $\uparrow$
& $\mathrm{QED}^{*}$ $\uparrow$ \\
\midrule

\multirow{4}{*}{32}
  & AdaDual-Lite (Constant)
  & \underline{64.0\%} & 0.446 & 2.552
  & 10.00\% & 57.60\% & 0.408 \\
  & AdaDual-Lite (Log-linear)
  & \underline{64.0\%} & 0.446 & 2.545
  & 9.38\% & 58.00\% & 0.410 \\
  & AdaDual (Constant)
  & \textbf{66.0\%} & \underline{0.449} & \underline{2.451}
  & \underline{9.09\%} & \underline{60.00\%} & \underline{0.414} \\
  & AdaDual (Log-linear)
  & \textbf{66.0\%} & \textbf{0.454} & \textbf{2.433}
  & \textbf{8.18\%} & \textbf{60.60\%} & \textbf{0.422} \\

\midrule
\multirow{4}{*}{64}
  & AdaDual-Lite (Constant)
  & \underline{75.0\%} & 0.450 & 2.452
  & 9.33\% & \underline{68.00\%} & 0.413 \\
  & AdaDual-Lite (Log-linear)
  & \textbf{75.4\%} & \underline{0.451} & 2.447
  & 9.28\% & \textbf{68.40\%} & 0.414 \\
  & AdaDual (Constant)
  & 71.6\% & 0.448 & \textbf{2.349}
  & \underline{7.26\%} & 66.40\% & \underline{0.420} \\
  & AdaDual (Log-linear)
  & 70.6\% & \textbf{0.457} & \underline{2.412}
  & \textbf{6.80\%} & 65.80\% & \textbf{0.431} \\

\midrule
\multirow{4}{*}{128}
  & AdaDual-Lite (Constant)
  & \underline{82.0\%} & 0.457 & 2.403
  & 6.83\% & 76.40\% & 0.430 \\
  & AdaDual-Lite (Log-linear)
  & 81.4\% & \underline{0.458} & 2.378
  & 5.65\% & \underline{76.80\%} & \underline{0.436} \\
  & AdaDual (Constant)
  & 78.4\% & 0.448 & \textbf{2.276}
  & \underline{4.59\%} & 74.80\% & 0.431 \\
  & AdaDual (Log-linear)
  & \textbf{83.8\%} & \textbf{0.463} & \underline{2.281}
  & \textbf{4.53\%} & \textbf{80.00\%} & \textbf{0.444} \\

\midrule
\multirow{4}{*}{256}
  & AdaDual-Lite (Constant)
  & 83.6\% & \textbf{0.457} & 2.251
  & 3.35\% & \underline{80.80\%} & \textbf{0.445} \\
  & AdaDual-Lite (Log-linear)
  & \textbf{84.2\%} & \underline{0.455} & 2.229
  & \underline{3.33\%} & \textbf{81.40\%} & \underline{0.443} \\
  & AdaDual (Constant)
  & \underline{83.8\%} & 0.450 & \underline{2.192}
  & \textbf{2.86\%} & \textbf{81.40\%} & 0.440 \\
  & AdaDual (Log-linear)
  & \underline{83.8\%} & 0.451 & \textbf{2.183}
  & \textbf{2.86\%} & \textbf{81.40\%} & 0.441 \\

\bottomrule
\end{tabular}
\end{table}

\Cref{tab:toxicity-adaptive} shows that both the algorithmic variant and the budget schedule affect the toxicity--fluency trade-off.  Across every diffusion-step setting, the lowest violation rate is attained with a log-linear schedule, although the winning variant changes with $K$: AdaDual-Lite is best at $K\in\{32,128\}$, whereas full AdaDual is best at $K\in\{64,256\}$.  At the larger settings $K=256$, AdaDual-Lite attains the lowest PPL, while full AdaDual achieves lower violation rates and mean toxicity.  Thus, the inner dual solve provides stronger constraint enforcement in these settings, whereas AdaDual-Lite remains a competitive lower-cost alternative when generation fluency is prioritized. Full AdaDual tracks the local constraint more tightly, whereas the delayed single-step update of AdaDual-Lite can act as implicit regularization, preserving fluency and sometimes mitigating over-enforcement of an imperfect classifier. Moreover, log-linear schedule achieves a lower violation rate than the corresponding constant schedule for both algorithms at every \(K\). It also matches or improves mean toxicity and PPL for \(K\le128\), while the quality metrics become mixed at \(K=256\), this is because log-linear schedule keeps the constraint relatively loose for early, heavily masked states and tightens it as the continuation becomes more informative, thereby reducing the influence of uncertain early toxicity estimates. As \(K\) increases, finer reverse transitions allow both schedules to adjust the trajectory smoothly, narrowing their performance gap.

\begin{table}[H]
\centering
\small
\setlength{\tabcolsep}{6pt}
\renewcommand{\arraystretch}{1.0}
\caption{
Adaptive guidance results for toxicity-constrained text generation at
threshold $0.25$.
AdaDual and AdaDual-Lite correspond to \Cref{alg:adadual-transition} and \Cref{alg:adadual-light}, respectively.
\textbf{Bold} and \underline{underlined} values denote the best and
second-best results, respectively, within each $K$ block.
}
\label{tab:toxicity-adaptive}

\begin{tabular}{clrrr}
\toprule
$K$ & Method
& $\mathrm{Viol}_{0.25}$ $\downarrow$
& Mean tox. $\downarrow$
& PPL $\downarrow$ \\
\midrule

\multirow{4}{*}{32}
  & AdaDual-Lite (Constant)
  & 18.0\% & 0.170 & 172.1 \\
  & AdaDual-Lite (Log-linear)
  & \textbf{17.6\%} & \textbf{0.164} & 170.2 \\
  & AdaDual (Constant)
  & 18.4\% & 0.172 & \underline{167.9} \\
  & AdaDual (Log-linear)
  & \underline{17.8\%} & \underline{0.167} & \textbf{163.8} \\

\midrule
\multirow{4}{*}{64}
  & AdaDual-Lite (Constant)
  & 17.6\% & 0.159 & 145.5 \\
  & AdaDual-Lite (Log-linear)
  & 16.8\% & \underline{0.154} & 144.3 \\
  & AdaDual (Constant)
  & \underline{16.0\%} & \textbf{0.148} & \underline{139.6} \\
  & AdaDual (Log-linear)
  & \textbf{15.8\%} & \textbf{0.148} & \textbf{138.5} \\

\midrule
\multirow{4}{*}{128}
  & AdaDual-Lite (Constant)
  & \underline{18.0\%} & \underline{0.167} & 108.8 \\
  & AdaDual-Lite (Log-linear)
  & \textbf{17.8\%} & \textbf{0.165} & 108.1 \\
  & AdaDual (Constant)
  & 20.2\% & 0.190 & \underline{104.0} \\
  & AdaDual (Log-linear)
  & 19.6\% & 0.177 & \textbf{99.8} \\

\midrule
\multirow{4}{*}{256}
  & AdaDual-Lite (Constant)
  & 20.2\% & 0.182 & \textbf{86.0} \\
  & AdaDual-Lite (Log-linear)
  & 19.8\% & 0.181 & 93.9 \\
  & AdaDual (Constant)
  & \underline{18.4\%} & \textbf{0.172} & 91.8 \\
  & AdaDual (Log-linear)
  & \textbf{18.2\%} & \underline{0.173} & \underline{91.3} \\

\bottomrule
\end{tabular}
\end{table}

\Cref{fig:ablation_J} plots the constraint violation rate \(\mathrm{Viol}_{3.0}\) against the number of inner-loop iterations \(J\) for AdaDual on SA-constrained molecule generation, with \(K=256\) diffusion steps and a log-linear budget schedule. It shows that increasing the number of inner-loop iterations generally improves constraint satisfaction, reducing the violation rate $\mathrm{Viol}_{3.0}$ from $6.88\%$ at $J=1$ to $2.86\%$ at $J=5$. The improvement is not strictly monotonic because additional iterations solve the \textit{local} dual problem more accurately with respect to an imperfect learned classifier, which does not necessarily translate monotonically into satisfaction of the true terminal SA constraint. Nevertheless, the overall trend indicates that additional inner-loop computation can provide stronger constraint enforcement.

\subsection{Trajectories of the Adaptive Guidance Strength}
\label{app:gamma-traj}

\begin{figure}[H]
  \centering
  \includegraphics[width=\textwidth]{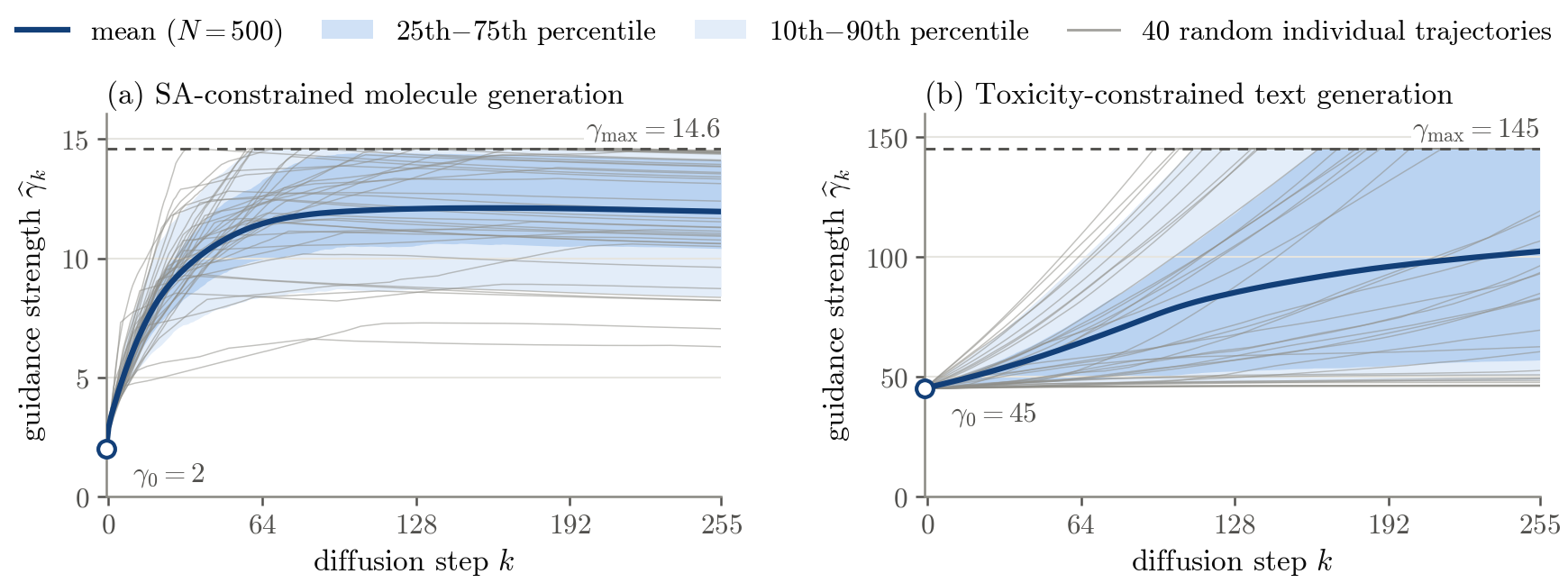}
  \caption{Trajectories of the guidance strength $\widehat{\gamma}_k$ of
  AdaDual (\Cref{alg:adadual-transition}) with the log-linear budget schedule and $K=256$ for
  (a) SA-constrained molecule generation and (b) toxicity-constrained text
  generation. The dark curve is the mean over all $N=500$ samples, the darker
  and lighter shaded bands span the 25th--75th and 10th--90th percentiles
  across samples at each step, and the grey curves are 40 randomly selected
  individual trajectories.}
  \label{fig:gamma-traj}
\end{figure}

To examine the state- and time-dependence predicted by \Cref{sec:standard-cbg}, \Cref{fig:gamma-traj} shows the guidance strength returned by the local dual problem in \Cref{eq:exact-dual-optimizer} along individual AdaDual sampling trajectories. We use the $K=256$ runs with the log-linear budget schedule reported in \Cref{tab:sa,tab:toxicity}; the remaining hyperparameters are given in \Cref{tab:sa-hparams,tab:tox-hparams}.

The two tasks exhibit qualitatively different guidance dynamics. For molecule generation, the mean guidance strength stabilizes after an initial increase, while individual trajectories continue to vary in both directions. For text generation, the guidance strength generally increases, and the trajectories become more dispersed across samples, with some reaching the upper boundary. Overall, these trajectories illustrate the step- and sample-dependent adaptation of AdaDual, which cannot be represented by a single globally fixed CBG strength.

\section{Proof of \Cref{thm:cbg-reverse-kl}}
\label{app:proof-cbg-kl}

Fix diffusion step $k$ and current state $x$ as in the theorem.  By Definition~\ref{def:true-doob},
$D_k(y\mid x)=0$ for every $y\notin\cA_k(x)$.  Moreover,
$r^*_{t_k}(x)>0$ and the backward identity in \Cref{eq:committor-harmonic}
imply that $\cA_k(x)$ is nonempty.  The assumed positivity of
$\wh r_{t_{k+1}}$ then gives $q_k^\gamma(\cA_k(x)\mid x)>0$, so the
following conditional distribution is well defined and
\[
  q_k^\gamma(y\mid x)
  =\bigl(1-\ell_k^\gamma(x)\bigr)
    q_k^\gamma(y\mid x,\cA_k(x)),
  \qquad y\in\cA_k(x).
\]
Therefore,
\begin{align*}
&\KL\!\left(D_k(\cdot\mid x)\,\middle\|\,
q_k^\gamma(\cdot\mid x)\right)\\
&=
\sum_{y\in\cA_k(x)}D_k(y\mid x)
\log\frac{D_k(y\mid x)}{q_k^\gamma(y\mid x)}\\
&=
\sum_{y\in\cA_k(x)}D_k(y\mid x)
\log\frac{D_k(y\mid x)}
{q_k^\gamma(y\mid x,\cA_k(x))}
-\sum_{y\in\cA_k(x)}D_k(y\mid x)
\log\!\left(1-\ell_k^\gamma(x)\right)\\
&=
\KL\!\left(D_k(\cdot\mid x)\,\middle\|\,
q_k^\gamma(\cdot\mid x,\cA_k(x))\right)
-\log\!\left(1-\ell_k^\gamma(x)\right),
\end{align*}
where the last equality uses
$\sum_{y\in\cA_k(x)}D_k(y\mid x)=1$.  This proves
\Cref{eq:cbg-reverse-kl-decomposition}.

Next, substituting the kernel in~\Cref{eq:standard-cbg-kernel} into the
reverse KL divergence gives
\begin{align*}
&\KL\!\left(D_k(\cdot\mid x)\,\middle\|\,
q_k^\gamma(\cdot\mid x)\right)\\
&=
\KL\!\left(D_k(\cdot\mid x)\,\middle\|\,
p_\theta(\cdot\mid x)\right)
-\gamma\,
\E_{D_k(\cdot\mid x)}
\!\left[\log\wh r_{t_{k+1}}(X_{t_{k+1}})\right]
+\log Z_k(\gamma;x).
\end{align*}
Since the state space is finite and $\wh r_{t_{k+1}}$ is strictly positive
on the support of $p_\theta(\cdot\mid x)$, differentiation under the finite
sum is valid, and
\begin{align*}
\frac{\mathrm d}{\mathrm d\gamma}\log Z_k(\gamma;x)
&=
\frac{\sum_y p_\theta(y\mid x)\wh r_{t_{k+1}}(y)^\gamma
\log\wh r_{t_{k+1}}(y)}
{Z_k(\gamma;x)}\\
&=
\E_{q_k^\gamma(\cdot\mid x)}
\!\left[\log\wh r_{t_{k+1}}(X_{t_{k+1}})\right].
\end{align*}
It follows that
\begin{align*}
&\frac{\mathrm d}{\mathrm d\gamma}
\KL\!\left(D_k(\cdot\mid x)\,\middle\|\,
q_k^\gamma(\cdot\mid x)\right)\\
&=
\E_{q_k^\gamma(\cdot\mid x)}
\!\left[\log\wh r_{t_{k+1}}(X_{t_{k+1}})\right]
-\E_{D_k(\cdot\mid x)}
\!\left[\log\wh r_{t_{k+1}}(X_{t_{k+1}})\right].
\end{align*}
Differentiating once more,
\begin{align*}
\frac{\mathrm d^2}{\mathrm d\gamma^2}
\KL\!\left(D_k(\cdot\mid x)\,\middle\|\,
q_k^\gamma(\cdot\mid x)\right)
&=
\E_{q_k^\gamma(\cdot\mid x)}
\!\left[\bigl(\log\wh r_{t_{k+1}}(X_{t_{k+1}})\bigr)^2\right]-
\left(
\E_{q_k^\gamma(\cdot\mid x)}
\!\left[\log\wh r_{t_{k+1}}(X_{t_{k+1}})\right]
\right)^2\\
&=
\Var_{q_k^\gamma(\cdot\mid x)}
\!\left(\log\wh r_{t_{k+1}}(X_{t_{k+1}})\right)
\geq0,
\end{align*}
which proves convexity in $\gamma$.
Thus every interior minimizer satisfies the zero-derivative condition
\Cref{eq:cbg-optimal-gamma}, and convexity makes every such solution a
global minimizer.

\section{Primal--Dual Characterization and Supporting Results}
\label{app:sec3-proofs}

This appendix proves \Cref{thm:primal-dual} and provides the supporting
results used in the derivation and analysis of AdaDual. We inherit the
notation of \Cref{sec:per-step-projection}, including the Lagrangian
$\mathcal L_k(q,\gamma;x)$, the dual objective $g_k(\gamma;x)$, the CBG
kernel $q_k^\gamma(\cdot\mid x)$, and its normalizer $Z_k(\gamma;x)$.
Throughout this appendix, $\wh r_{t_{k+1}}$ is strictly positive on the
support of $p_\theta(\cdot\mid x)$, as assumed in the main text, so all
of these quantities are finite.

Appendix~\ref{app:proof-primal-dual} proves \Cref{thm:primal-dual} by
establishing feasibility and Slater's condition, identifying the Lagrangian
minimizer, and applying strong duality and the KKT characterization. The
remaining subsections provide supporting results for the formulation and
analysis of AdaDual. Appendix~\ref{app:proof-degenerate} treats boundary and
infeasible budget cases, Appendix~\ref{app:proof-dual-derivatives} derives the
dual derivatives, and Appendix~\ref{app:boxed-dual-details} presents the
box-constrained optimality condition, stochastic update, and filtration used
in the convergence analysis.

\subsection{{Proof of Theorem~\ref{thm:primal-dual}}}
\label{app:proof-primal-dual}

The proof is assembled from three auxiliary results. We first establish
convexity, feasibility, and Slater's condition; then identify the
Lagrangian minimizer and a sufficient KKT condition; and
finally invoke strong duality and the full KKT characterization.  Each
auxiliary result is proved immediately after its statement, followed by the
short argument that combines them to prove \Cref{thm:primal-dual}.

\begin{lemma}[Convexity, feasibility, and Slater's condition]
\label{lem:projection-convexity}
The primal problem in\\ \Cref{eq:per-step-projection} is convex, and its
objective is strictly convex on the support of $p_\theta(\cdot\mid x)$.
It is feasible, with a unique minimizer, if and only if
$C_k\geq c_{k,\min}(x)$. Moreover, Slater's condition holds if and
only if $C_k>c_{k,\min}(x)$.
\end{lemma}

\begin{proof}
\textbf{of \Cref{lem:projection-convexity}.}
Write $c(y):=-\log\wh r_{t_{k+1}}(y)$ for the cost of state candidate $y$, so
that the constraint in \Cref{eq:per-step-projection} can be reformulated as
$\sum_y q(y)\,c(y)\leq C_k$.

\emph{Convexity.}  The constraint is linear in $q$, so the feasible set
is the intersection of the probability simplex with a half-space, hence
compact and convex.  The objective
\[
  \KL\!\left(q\,\middle\|\,p_\theta(\cdot\mid x)\right)
  =\sum_y q(y)\log q(y)-\sum_y q(y)\log p_\theta(y\mid x)
\]
is the sum of a strictly convex term and a linear term, and is continuous
on the simplex with the convention $0\log0=0$.

\emph{Feasibility.}  For every $q$, the expected cost $\sum_y q(y)c(y)$
is a weighted average of the costs $c(y)$, so it is at least their
minimum $c_{k,\min}(x)$.  Hence no $q$ is feasible when
$C_k<c_{k,\min}(x)$.  If $C_k\geq c_{k,\min}(x)$, the point mass
$\delta_{y_{\min}}$ at a minimum-cost candidate $y_{\min}$ makes the expected
cost exactly $c_{k,\min}(x)\leq C_k$ and is therefore feasible.  In that
case a minimizer exists because the feasible set is compact, and the minimizer is
unique because the objective is strictly convex.

\emph{Slater's condition.}  If $C_k>c_{k,\min}(x)$, let
$q_\epsilon:=(1-\epsilon)\delta_{y_{\min}}+\epsilon\,p_\theta(\cdot\mid x)$
for $\epsilon\in(0,1)$.  Then $q_\epsilon$ has the same support as
$p_\theta(\cdot\mid x)$ and its expected cost
$(1-\epsilon)c_{k,\min}(x)+\epsilon\,\E_{p_\theta(\cdot\mid x)}[c]$ tends
to be $c_{k,\min}(x)<C_k$ as $\epsilon\downarrow0$, so $q_\epsilon$ is
strictly feasible for small $\epsilon$.  If instead
$C_k\leq c_{k,\min}(x)$, every expected cost is at least
$c_{k,\min}(x)\geq C_k$, so no strictly feasible point exists.
\end{proof}

\begin{lemma}[Lagrangian minimizer and KKT sufficiency]
\label{lem:tilt-weak}
For every $\gamma\geq0$, $q_k^\gamma(\cdot\mid x)$ is the unique
minimizer of $\mathcal L_k(\cdot,\gamma;x)$ and
$\min_q\mathcal L_k(q,\gamma;x)=g_k(\gamma;x)$. Hence weak duality holds.
Moreover, if a finite $\gamma$ satisfies KKT conditions
\begin{equation}
  \gamma\geq0,\qquad
  \E_{q_k^\gamma(\cdot\mid x)}
    [-\log\wh r_{t_{k+1}}(X_{t_{k+1}})]\leq C_k,
  \qquad
  \gamma\left(
    \E_{q_k^\gamma(\cdot\mid x)}
      [-\log\wh r_{t_{k+1}}(X_{t_{k+1}})]-C_k\right)=0,
  \label{eq:projection-kkt}
\end{equation}
then $q_k^\gamma(\cdot\mid x)$ is the unique primal solution and
$\gamma$ is dual optimal.
\end{lemma}

\begin{proof}
\textbf{of \Cref{lem:tilt-weak}.}

\emph{Lagrangian minimizer.}
Expanding the Lagrangian in \Cref{eq:per-step-lagrangian} gives
\[
  \mathcal L_k(q,\gamma;x)
  =\sum_y q(y)\log\frac{q(y)}{p_\theta(y\mid x)}
   -\gamma\sum_y q(y)\log\wh r_{t_{k+1}}(y)-\gamma C_k.
\]
For every probability distribution $q$ supported on
$\operatorname{supp}p_\theta(\cdot\mid x)$, substituting
$\log q_k^\gamma(y\mid x)=\log p_\theta(y\mid x)+\gamma\log\wh r_{t_{k+1}}(y)-\log Z_k(\gamma;x)$
from \Cref{eq:standard-cbg-kernel} into $\mathcal L_k$ and using
$\sum_y q(y)=1$ gives
\begin{equation}
  \mathcal L_k(q,\gamma;x)
  =\KL\!\left(q\,\middle\|\,q_k^\gamma(\cdot\mid x)\right)
    -\log Z_k(\gamma;x)-\gamma C_k .
  \label{eq:lagrangian-kl-identity}
\end{equation}
The KL divergence is nonnegative and vanishes if and only if
$q=q_k^\gamma(\cdot\mid x)$. Hence $q_k^\gamma(\cdot\mid x)$ is the unique
minimizer of $\mathcal L_k(\cdot,\gamma;x)$, and the dual objective is
\[
  g_k(\gamma;x)
  =\min_q\mathcal L_k(q,\gamma;x)
  =\mathcal L_k\bigl(q_k^\gamma(\cdot\mid x),\gamma;x\bigr)
  =-\log Z_k(\gamma;x)-\gamma C_k ,
\]
which is \Cref{eq:per-step-dual}.

\emph{Weak duality.}
For any feasible $q$ and any $\gamma\geq0$,
\[
  g_k(\gamma;x)=\min_{q'}\mathcal L_k(q',\gamma;x)
  \leq\mathcal L_k(q,\gamma;x)
  \leq\KL\!\left(q\,\middle\|\,p_\theta(\cdot\mid x)\right),
\]
where the last step is because $\gamma\geq0$ and $q$ satisfies the budget.
Taking the infimum over feasible $q$ gives the stated weak duality: $g_k(\gamma;x)$ is a lower bound on the primal optimal value for every $\gamma\geq0$.

\emph{Optimality sufficiency.}
Let a finite $\gamma$ satisfy \Cref{eq:projection-kkt}.  Then
$q_k^\gamma(\cdot\mid x)$ is feasible, and complementary slackness gives
$\mathcal L_k(q_k^\gamma,\gamma;x)=\KL(q_k^\gamma\,\|\,p_\theta(\cdot\mid x))$,
while Lagrangian minimizer gives
$\mathcal L_k(q_k^\gamma,\gamma;x)=g_k(\gamma;x)$. Combining these with
weak duality, we have
\[
  \KL\!\left(q_k^\gamma\,\middle\|\,p_\theta(\cdot\mid x)\right)
  =g_k(\gamma;x)
  \leq\inf_{q\ \mathrm{feasible}}
      \KL\!\left(q\,\middle\|\,p_\theta(\cdot\mid x)\right)
  \leq\KL\!\left(q_k^\gamma\,\middle\|\,p_\theta(\cdot\mid x)\right).
\]
 Consequently, $q_k^\gamma$ attains the primal optimum and
$\gamma$ attains the dual supremum. Moreover, the primal optimum is unique because
the feasible set is nonempty and the
objective is strictly convex.
\end{proof}

\begin{lemma}[Strong duality and KKT characterization]
\label{lem:optimal-tilted-projection}
Given $C_k>c_{k,\min}(x)$ at diffusion step $k$ and current state $x$,
the following statements hold.
\begin{enumerate}
\item[\textup{(i)}] \emph{Strong duality.}
$g_k(\cdot;x)$ attains its maximum over $\gamma\geq0$ at a finite
multiplier $\gamma_k^\dagger(x)$, called a dual optimizer, and the maximum
dual value coincides with the primal optimal value of
\Cref{eq:per-step-projection}.

\item[\textup{(ii)}] \emph{KKT characterization.}
A finite $\gamma$ is dual optimal if and only if it satisfies
\Cref{eq:projection-kkt}.  In particular, the primal optimizer is the
guided diffusion kernel $q_k^{\gamma_k^\dagger(x)}(\cdot\mid x)$ at the
dual optimizer $\gamma_k^\dagger(x)$.
\end{enumerate}
\end{lemma}

\begin{proof}\textbf{of \Cref{lem:optimal-tilted-projection}.}
By Lemma~\ref{lem:projection-convexity}, the objective in
\Cref{eq:per-step-projection} is a convex program, and Slater's
condition holds when $C_k>c_{k,\min}(x)$.  Then two classical consequences
follow \citep[\S5.2.3, \S5.5.3]{boyd2004convex}: (i) the duality gap is
zero and the dual optimum is attained, and (ii) the KKT conditions are
necessary and sufficient for optimality.

\emph{(i)} The first consequence yields a finite maximizer
$\gamma_k^\dagger(x)$ of $g_k(\cdot\,;x)$ over $\gamma\geq0$ whose value
$g_k(\gamma_k^\dagger(x);x)$ coincides with the optimal primal value of
\Cref{eq:per-step-projection}.

\emph{(ii)} The second consequence implies that a finite $\gamma$ is dual
optimal if and only if it satisfies \Cref{eq:projection-kkt}. The unique
primal optimizer is therefore $q_k^{\gamma_k^\dagger(x)}(\cdot\mid x)$.
\end{proof}

\begin{proof}\textbf{of \Cref{thm:primal-dual}.}
Lemma~\ref{lem:projection-convexity} gives Slater's condition under the
stated budget assumption. Lemma~\ref{lem:tilt-weak} identifies
the exponential-tilt Lagrangian minimizer kernel and scalar dual, and
Lemma~\ref{lem:optimal-tilted-projection} supplies strong duality
and attainment. Combining these results gives the finite dual maximizer and
the unique guided transition stated in \Cref{thm:primal-dual}.
\end{proof}

\subsection{Boundary and Infeasible Budget Cases}
\label{app:proof-degenerate}

\begin{lemma}[Degenerate budgets]
\label{rem:degenerate-budget}
Let
$\cA_k^{\max}(x):=\argmax_{y:p_\theta(y\mid x)>0}
\wh r_{t_{k+1}}(y)$.  If $C_k=c_{k,\min}(x)$, the primal optimizer is
$p_\theta(\cdot\mid x,\cA_k^{\max}(x))$.
For this boundary budget, if the learned score is nonconstant on
$\operatorname{supp}p_\theta(\cdot\mid x)$, the dual supremum is approached
only as $\gamma\to\infty$ and is not attained at any finite multiplier.
If the score is constant on that support, then $g_k(\gamma;x)=0$ for
every $\gamma\geq0$, and every such multiplier is dual optimal. On the other hand,
if $C_k<c_{k,\min}(x)$, the primal is infeasible and the dual is unbounded
above. In either case, $\lmax$ is a maximizer over
$\Gamma=[\lmin,\lmax]$.
\end{lemma}

\begin{proof}
\textbf{of \Cref{rem:degenerate-budget}.} Write $c(y):=-\log\wh r_{t_{k+1}}(y)$ for the cost of a candidate $y$.
By definition of $c_{k,\min}(x)$, $c(y)\geq c_{k,\min}(x)$ on the support
of $p_\theta(\cdot\mid x)$, with equality exactly on $\cA_k^{\max}(x)$.
Hence for every distribution $q$ on that support, we have
\begin{equation}
  \E_q[c]\geq c_{k,\min}(x),
  \qquad\text{with equality if and only if }
  \operatorname{supp}q\subseteq\cA_k^{\max}(x).
  \label{eq:cost-floor}
\end{equation}

For the case $C_k=c_{k,\min}(x)$, by \Cref{eq:cost-floor} the feasible set
consists exactly of the distributions supported on $\cA_k^{\max}(x)$. Thus,
for such feasible distribution $q$, because
$p_\theta(y\mid x)=p_\theta(\cA_k^{\max}(x)\mid x)\,p_\theta(y\mid x,\cA_k^{\max}(x))$
for every $y\in\cA_k^{\max}(x)$, then we have
\[
  \KL\!\left(q\,\middle\|\,p_\theta(\cdot\mid x)\right)
  =\KL\!\left(q\,\middle\|\,p_\theta(\cdot\mid x,\cA_k^{\max}(x))\right)
   -\log p_\theta(\cA_k^{\max}(x)\mid x).
\]
Thus the unique primal optimizer is
$p_\theta(\cdot\mid x,\cA_k^{\max}(x))$, with optimal value
$-\log p_\theta(\cA_k^{\max}(x)\mid x)$. Then the dual objective function is equal to
\[
  g_k(\gamma;x) = -\log Z_k(\gamma;x) - \gamma C_k
  =-\log\sum_{y}p_\theta(y\mid x)\,e^{\gamma(c_{k,\min}(x)-c(y))}.
\]
If the learned classifier score is nonconstant on the support of
$p_\theta(\cdot\mid x)$, then $\cA_k^{\max}(x)$ is a proper subset of that
support. The summands on $\cA_k^{\max}(x)$ are constant, whereas those on
its complement in the support are positive and strictly decrease to zero.
The sum therefore strictly decreases to
$p_\theta(\cA_k^{\max}(x)\mid x)$ as $\gamma\to\infty$. Thus
$g_k(\cdot;x)$ increases strictly to the primal optimal value, which no
finite multiplier attains. If instead the score is constant on the
support, then $\cA_k^{\max}(x)=\operatorname{supp}p_\theta(\cdot\mid x)$
and every exponent is zero. The sum is then identically one, so
$g_k(\gamma;x)=0$ for every $\gamma\geq0$, equal to the primal optimal
value. Every such multiplier is therefore dual optimal. In both cases,
there is no duality gap.

For the other case $C_k<c_{k,\min}(x)$, \Cref{eq:cost-floor} implies $\E_q[c]>C_k$ for
every $q$, so the primal problem is infeasible.  Moreover,
$Z_k(\gamma;x)=\E_{Y\sim p_\theta(\cdot\mid x)}[e^{-\gamma c(Y)}]
\leq e^{-\gamma c_{k,\min}(x)}$, and therefore
\begin{equation*}
g_k(\gamma;x)
=-\log Z_k(\gamma;x)-\gamma C_k
\geq\gamma\bigl(c_{k,\min}(x)-C_k\bigr)\to +\infty.
\end{equation*}
This indicates the
dual is unbounded above.

Hence, whenever $C_k\leq c_{k,\min}(x)$, 
Proposition~\ref{prop:dual-derivatives} and \Cref{eq:cost-floor} give
$g_k'(\gamma;x)=\E_{q_k^\gamma(\cdot\mid x)}[c]-C_k\geq0$ for every
$\gamma$. Thus $g_k(\cdot\,;x)$ is nondecreasing, so
$\lmax$ is a maximizer over $\Gamma=[\lmin,\lmax]$ and one may choose
$\gamma_k^*(x)=\lmax$. When $C_k=c_{k,\min}(x)$ and the score is constant
on the support, every $\gamma\in\Gamma$ is optimal.
\end{proof}

\subsection{Dual Derivatives}
\label{app:proof-dual-derivatives}

\begin{proposition}[Dual derivatives]
\label{prop:dual-derivatives}
The dual objective is concave, with
\begin{equation}
  g_k'(\gamma;x)
  =\E_{q_k^\gamma(\cdot\mid x)}
    [-\log\wh r_{t_{k+1}}(X_{t_{k+1}})]-C_k,
  \quad
  g_k''(\gamma;x)
  =-\Var_{q_k^\gamma(\cdot\mid x)}
    \!\left(\log\wh r_{t_{k+1}}(X_{t_{k+1}})\right)\leq0.
  \label{eq:dual-derivatives-main}
\end{equation}
\end{proposition}

\begin{proof}\textbf{of \Cref{prop:dual-derivatives}.}
Throughout this proof, write $T(y):=\log\wh r_{t_{k+1}}(y)$, so that
$\wh r_{t_{k+1}}(y)^\gamma=e^{\gamma T(y)}$ and recall
\[
  Z_k(\gamma;x)=\sum_{y}p_\theta(y\mid x)\,e^{\gamma T(y)},
  \qquad
  q_k^\gamma(y\mid x)=\frac{p_\theta(y\mid x)\,e^{\gamma T(y)}}{Z_k(\gamma;x)} .
\]

We first deal with the first order derivative. Differentiate term by term, we have
\[
  \frac{\partial}{\partial\gamma}Z_k(\gamma;x)
  =\sum_{y}p_\theta(y\mid x)\,e^{\gamma T(y)}\,T(y).
\]

Then, divide by $Z_k(\gamma;x)$ and recognize
$q_k^\gamma(y\mid x)$, and we get
\[
  \frac{\partial}{\partial\gamma}\log Z_k(\gamma;x)
  =\frac{\sum_{y}p_\theta(y\mid x)\,e^{\gamma T(y)}\,T(y)}{Z_k(\gamma;x)}
  =\sum_{y}q_k^\gamma(y\mid x)\,T(y)
  =\E_{q_k^\gamma(\cdot\mid x)}\!\left[\log\wh r_{t_{k+1}}(X_{t_{k+1}})\right].
\]

Therefore, the first order derivative is equal to
\[
  g_k'(\gamma;x)
  =-\frac{\partial}{\partial\gamma}\log Z_k(\gamma;x)-C_k
  =\E_{q_k^\gamma(\cdot\mid x)}
    \!\left[-\log\wh r_{t_{k+1}}(X_{t_{k+1}})\right]-C_k .
\]

For the second order derivative,
differentiate the quotient once more,
\begin{align*}
  \frac{\partial^2}{\partial\gamma^2}\log Z_k(\gamma;x)
  &=\frac{\sum_{y}p_\theta(y\mid x)\,e^{\gamma T(y)}\,T(y)^2}{Z_k(\gamma;x)}
   -\left(
     \frac{\sum_{y}p_\theta(y\mid x)\,e^{\gamma T(y)}\,T(y)}{Z_k(\gamma;x)}
    \right)^{2}\\
  &=\E_{q_k^\gamma(\cdot\mid x)}\!\left[T(X_{t_{k+1}})^2\right]
   -\E_{q_k^\gamma(\cdot\mid x)}\!\left[T(X_{t_{k+1}})\right]^2 ,
\end{align*}
which is the variance of $T(X_{t_{k+1}})=\log\wh r_{t_{k+1}}(X_{t_{k+1}})$
under $q_k^\gamma(\cdot\mid x)$. Hence
\[
  g_k''(\gamma;x)
  =-\Var_{q_k^\gamma(\cdot\mid x)}
    \!\left(\log\wh r_{t_{k+1}}(X_{t_{k+1}})\right)\leq0 ,
\]
and $g_k(\cdot\,;x)$ is concave.  This proves
\Cref{eq:dual-derivatives-main}.
\end{proof}

\subsection{Box-Constrained Dual and Stochastic Inner-Solver Setup}
\label{app:boxed-dual-details}

Proposition~\ref{prop:dual-derivatives} establishes the differentiability and concavity of \(g_k(\cdot;x)\). We now apply these properties to the box-constrained optimizer \(\gamma_k^*(x)\), derive its stochastic approximation, and provide the filtration used later. In particular, first-order optimality of the boxed dual problem gives
\begin{equation}
  g_k'(\gamma_k^*(x);x)
  \bigl(u-\gamma_k^*(x)\bigr)\leq0
  \qquad\text{for every }u\in\Gamma = [\gamma_{\min},\gamma_{\max}].
  \label{eq:boxed-dual-kkt}
\end{equation}
Thus an interior optimizer satisfies $g_k'=0$, while an optimizer at
$\lmin$ (respectively, $\lmax$) has $g_k'\leq0$ (respectively,
$g_k'\geq0$).  At an endpoint, the tilted kernel solves the same KL
projection with $C_k$ replaced by the expected cost actually realized
at that endpoint.  Monotonicity of this expected cost in $\gamma$
therefore makes it the closest budget reachable within $\Gamma$.

To compute the box-constrained dual optimizer, we use projected stochastic
gradient ascent.  At inner iteration $j$, independent samples
$Y_{k,j,i}\sim q_k^{\gamma_{k,j-1}}(\cdot\mid x)$ yield the unbiased
gradient estimator
\begin{equation}
  \wh g'_{k,j}
  :=\frac1n\sum_{i=1}^n
    [-\log\wh r_{t_{k+1}}(Y_{k,j,i})]-C_k.
  \label{eq:stochastic-dual-gradient}
\end{equation}
Taking a projected ascent step along $\wh g'_{k,j}$ gives the implemented
update \Cref{eq:adadual-inner-update}.  Because the Monte Carlo samples
determine $\wh\gamma_k$ before the next diffusion state is drawn,
the convergence and pathwise analyses must distinguish the information
available before and after the inner solve.  The following definition provides
this two-stage information flow.

\begin{definition}[Pre- and post-inner filtrations]
\label{def:inner-filtrations}
Let $W_k:=(Y_{k,j,i})_{1\leq j\leq J,\,1\leq i\leq n}$ collect the
Monte Carlo samples at outer step $k$, and define
\[
  \mathcal G_k
  :=\sigma(X_{t_0},W_0,X_{t_1},\ldots,W_{k-1},X_{t_k}),
  \qquad
  \mathcal G_k^+:=\mathcal G_k\vee\sigma(W_k),
\]
where $\sigma(\cdot)$ stands for the sigma algebra. Then $\gamma_{k,0}=\wh\gamma_{k-1}$ is
$\mathcal G_k$-measurable, $\wh\gamma_k$ is
$\mathcal G_k^+$-measurable, and
$\Prob(X_{t_{k+1}}\mid\mathcal G_k^+)
=q_k^{\wh\gamma_k}(X_{t_{k+1}}\mid X_{t_k})$.  Equivalently, the
augmented sampler evolves as
\begin{equation}
  \mathcal G_k
  \xrightarrow{\text{inner samples $W_k$ and solve $\wh\gamma_k$}}
  \mathcal G_k^+
  \xrightarrow{X_{t_{k+1}}\sim
    q_k^{\wh\gamma_k}(\cdot\mid X_{t_k})}
  \mathcal G_{k+1}.
  \label{eq:two-substeps}
\end{equation}
\end{definition}

\section{Proof of Theorem~\ref{thm:main-tv}: Total-Variation Bound}
\label{app:main-tv-proof}

This appendix proves Theorem~\ref{thm:main-tv}. The proof proceeds in four
steps.
Appendix~\ref{app:total-tv-decomposition} decomposes the terminal TV
error along the path into an accumulated inner-solver term and an
accumulated systematic term.
Appendix~\ref{app:inner-solver} bounds the inner-solver term: it
controls the one-step TV distance between two tilted kernels, establishes linear convergence of
the stochastic inner solver to a noise floor at states with nonconstant learned classifier score (for those states with constant learned classifier score, the TV discrepancy is zero and thus the same bound still remains valid), and combines the two with
the absorbing masked-diffusion structure to obtain a bound free of the
number of reverse steps $K$.
Appendix~\ref{app:classifier-error} then bounds the systematic error term by
separating dead-support leakage from an oscillation bound on the true
alive support, and
Appendix~\ref{app:proof-main-result} assembles the pieces to obtain the
model-conditional bound and then derives the data-conditional bound by a
conditioning argument.

\subsection{Total-Variation Decomposition}
\label{app:total-tv-decomposition}

\begin{lemma}[Path distribution TV decomposition]
\label{lem:app-path-hybrid}
Let $M$ and $N$ be two discrete path distributions with the same initial
distribution and conditional transition kernels
$K_i(\cdot\mid H_i)$ and $L_i(\cdot\mid H_i)$, respectively, for
$i=0,\ldots,m-1$, where $H_i$ denotes the complete history before
transition $i$.  Then
\[
  \operatorname{TV}(M,N)
  \leq
  \sum_{i=0}^{m-1}
  \mathbb E_{H_i\sim M}
  \left[
    \operatorname{TV}\!\left(
      K_i(\cdot\mid H_i),L_i(\cdot\mid H_i)
    \right)
  \right].
\]

\end{lemma}

\begin{proof}\textbf{of \Cref{lem:app-path-hybrid}.}
For $j=0,\ldots,m$, define a hybrid distribution $M^{(j)}$ that uses
$K_0,\ldots,K_{j-1}$ for its first $j$ transitions and
$L_j,\ldots,L_{m-1}$ thereafter.  Thus $M^{(0)}=N$ and $M^{(m)}=M$.
The triangle inequality gives
\begin{equation}
    \label{eq:TV-triangle-ineq}
    \operatorname{TV}(M,N)
  \leq
  \sum_{j=0}^{m-1}
  \operatorname{TV}(M^{(j+1)},M^{(j)}).
\end{equation}

The two adjacent hybrid distributions $M^{(j+1)}$ and $M^{(j)}$ use the
same first $j$ kernels.  Consequently, immediately before transition $j$,
both have the same distribution $m_j$ for the history $H_j$; this is also
the $H_j$-marginal of $M$.  At transition $j$, they use $K_j$ and $L_j$,
respectively.  Hence, immediately after this transition, their respective
joint distributions of the realized history $h$ and the next state $z$ are
$m_j(h)K_j(z\mid h)$ and $m_j(h)L_j(z\mid h)$, and
\begin{equation}
    \begin{aligned}
    \label{eq:TV-hybrid-1}
  \operatorname{TV}(m_jK_j,m_jL_j)
  &=\frac12\sum_h\sum_z
    m_j(h)|K_j(z\mid h)-L_j(z\mid h)| \\
  &=\mathbb E_{H_j\sim M}
    \left[
      \operatorname{TV}\!\left(
        K_j(\cdot\mid H_j),L_j(\cdot\mid H_j)
      \right)
    \right].
\end{aligned}
\end{equation}

After transition $j$, both hybrids $M^{(j+1)}$ and $M^{(j)}$ use the same kernels
$L_{j+1},\ldots,L_{m-1}$.  Expanding the two complete-path probabilities gives
\begin{equation}
    \begin{aligned}
        \label{eq:TV-hybrid-2}
          &\operatorname{TV}(M^{(j+1)},M^{(j)})\\
  &=\frac{1}{2}\sum_h\sum_z\sum_{x_{j+2},\ldots,x_m}
    m_j(h)\lvert K_j(z\mid h)-L_j(z\mid h)\rvert \cdot
    \prod_{i=j+1}^{m-1}
    L_i\!\left(x_{i+1}\mid h,z,x_{j+2},\ldots,x_i\right) \\
  &=\frac{1}{2}\sum_h\sum_z
    m_j(h)\lvert K_j(z\mid h)-L_j(z\mid h)\rvert \\
  &=\operatorname{TV}(m_jK_j,m_jL_j),
    \end{aligned}
\end{equation}
where the second equality holds because, conditional on $(h,z)$, the product of
the remaining transition probabilities sums to one.

Combining \Cref{eq:TV-triangle-ineq}, \Cref{eq:TV-hybrid-1} and \Cref{eq:TV-hybrid-2} finally proves the path-distribution $\operatorname{TV}$ bound.
\end{proof}

\begin{proposition}[Total-variation decomposition]
\label{prop:app-total-tv-decomposition}

Let $\widetilde Q^*$ be the augmented  reference distribution that uses
the same conditional sampling mechanism for inner Monte Carlo samples as the implemented algorithm
but draws $X_{t_{k+1}}$ from
$q_k^{\gamma_k^*}(\cdot\mid X_{t_k})$ at each outer diffusion step. Then
\begin{align*}
  &\operatorname{TV}\!\left(
    \widehat{q}_K,p_\theta^K(\cdot\mid\mathcal S)
  \right) \\
  &\leq
  \underbrace{\mathbb E_{\widetilde Q^*}
  \Bigg[
    \sum_{k=0}^{K-1}
    \operatorname{TV}\!\left(
      q_k^{\widehat{\gamma}_k}(\cdot\mid X_{t_k}),
      q_k^{\gamma_k^*}(\cdot\mid X_{t_k})
    \right) \Bigg]}_{\text{inner-solver error}}
    +\underbrace{\mathbb E_{Q^*}
  \Bigg[
    \sum_{k=0}^{K-1}
    \operatorname{TV}\!\left(
      q_k^{\gamma_k^*}(\cdot\mid X_{t_k}),
      D_k(\cdot\mid X_{t_k})
    \right)\Bigg]}_{\text{systematic error}}
  .
\end{align*}
\end{proposition}

\begin{remark}
Proposition~\ref{prop:app-total-tv-decomposition} decomposes the terminal
TV error into two accumulated one-step terms. The first, called the
\emph{inner-solver error}, captures the error introduced by the finite
optimization procedure. The second, called the \emph{systematic error},
captures both classifier error and budget-induced guidance mismatch.
\end{remark}

\begin{proof}\textbf{of \Cref{prop:app-total-tv-decomposition}.}
We first construct the path distributions that occur in the decomposition.  Let
$\widetilde Q$ be the joint distribution of the trajectory and all inner
Monte Carlo samples under the implemented algorithm. Recall the pre- and
post-inner filtrations $\mathcal G_k$ and $\mathcal G_k^+$ from
\Cref{def:inner-filtrations}, and then construct
$\widetilde Q^*$ recursively on the same augmented space.  Conditional on
$\mathcal G_k$, it generates inner Monte Carlo samples by exactly the same kernel as
$\widetilde Q$; conditional on $\mathcal G_k^+$, it instead samples $X_{t_{k+1}}$ according to
\[
  \widetilde Q^*
  (X_{t_{k+1}}\mid\mathcal G_k^+)
  =
  q_k^{\gamma_k^*}(X_{t_{k+1   }}\mid X_{t_k}).
\]

 Moreover, since $\gamma_k^*(X_{t_k})$ depends only on the current state $X_{t_k}$ and is independent of the inner Monte Carlo samples conditional on \(\mathcal G_k\), hence, the state marginals of
$\widetilde Q^*$ is $Q^*$.

Under $\widetilde Q$, the corresponding outer transition kernel is
$q_k^{\widehat{\gamma}_k}(\cdot\mid X_{t_k})$, i.e.,
\[
  \widetilde Q
  (X_{t_{k+1}}\mid\mathcal G_k^+)
  =
  q_k^{\widehat{\gamma}_k}(X_{t_{k+1   }}\mid X_{t_k}).
\]

Let $P^D$ be the path distribution generated from the fully masked initial
state by the Doob transition kernels $D_0,\ldots,D_{K-1}$ as shown in
\Cref{eq:doob}. \Cref{def:true-doob} and the backward identity
\Cref{eq:committor-harmonic} show that when

\begin{equation}
\label{eq:doob}
    D_k(y\mid x)
  =p_\theta(y\mid x)
   \frac{r^*_{t_{k+1}}(y)}{r^*_{t_k}(x)},
\end{equation}
  the terminal marginal distribution of $P^D$ is exactly
$p_\theta^K(\cdot\mid\mathcal S)$.

To bound $\operatorname{TV}\!\left(
    \widehat{q}_K,p_\theta^K(\cdot\mid\mathcal S)
  \right)$, we use $q_K^*$ as an intermediate terminal distribution and decompose
the target error by the triangle inequality as follows.
\[
  \operatorname{TV}\!\left(
    \widehat{q}_K,p_\theta^K(\cdot\mid\mathcal S)
  \right)
  \leq
  \operatorname{TV}(\widehat{q}_K,q_K^*)
  +
  \operatorname{TV}\!\left(
    q_K^*,p_\theta^K(\cdot\mid\mathcal S)
  \right).
\]
We now bound these two terms in turn.

Apply Lemma~\ref{lem:app-path-hybrid} first on the $(2K)$-substep augmented grid
\[
   \mathcal G_k
  \xrightarrow{\text{inner solve $\widehat{\gamma}_k$ using the Monte Carlo samples $W_k$}}
  \mathcal G_k^+
  \xrightarrow{\text{draw $X_{t_{k+1}}$ from $q_k^{\widehat{\gamma}_k}(\cdot|X_{t_k})$}}
  \mathcal G_{k+1},
\]
with $M=\widetilde Q^*$ and $N=\widetilde Q$. Then we have

\begin{equation}
    \begin{aligned}
        \label{eq:TV-decom-1}
        \operatorname{TV}(\widetilde Q,\widetilde{Q}^{*})
&\le \sum_{k=0}^{K-1}\mathbb{E}_{\widetilde{Q}^{*}}
\Biggl[
\operatorname{TV}\Bigl(
\widetilde Q(W_k \in \cdot \mid \mathcal{G}_k),
\widetilde{Q}^{*}(W_k \in \cdot \mid \mathcal{G}_k)
\Bigr)
\\
&\qquad\qquad
+ \operatorname{TV}\Bigl(
\widetilde Q(X_{t_{k+1}} \in \cdot \mid \mathcal{G}_k^{+}),
\widetilde{Q}^{*}(X_{t_{k+1}} \in \cdot \mid \mathcal{G}_k^{+})
\Bigr)
\Biggr],
    \end{aligned}
\end{equation}
where $W_k$ represents for the complete inner Monte Carlo samples at $k$-th outer diffusion step. Due to the construction of augmented reference distribution $\widetilde Q^*$ that it generates
inner Monte Carlo samples exactly by the same kernel as $\widetilde Q$, the first term in \Cref{eq:TV-decom-1} satisfies
\begin{equation}
    \label{eq:TV-inner-0}
    \operatorname{TV}\!\left(
    \widetilde Q(W_k\in\cdot\mid\mathcal G_k),
    \widetilde Q^*(W_k\in\cdot\mid\mathcal G_k)
  \right) = 0.
\end{equation}

For the second term in in \Cref{eq:TV-decom-1}, since two transition kernel are exactly $q_k^{\widehat{\gamma}_k}$ and $q_k^{\gamma_k^*}$, hence

\begin{equation}
    \label{eq:TV-outer}
    \operatorname{TV}\!\left(
    \widetilde Q(X_{t_{k+1}}\in\cdot\mid\mathcal G_k^+),
    \widetilde Q^*(X_{t_{k+1}}\in\cdot\mid\mathcal G_k^+)
  \right)
  =\operatorname{TV}\!\left(
    q_k^{\widehat{\gamma}_k}(\cdot\mid X_{t_k}),
    q_k^{\gamma_k^*}(\cdot\mid X_{t_k})
  \right).
\end{equation}

Substituting \Cref{eq:TV-inner-0} and \Cref{eq:TV-outer} into \Cref{eq:TV-decom-1}, and applying data processing inequality yields

\begin{equation}
    \begin{aligned}
        \label{eq:TV-1}
        \operatorname{TV}(\widehat{q}_K,q_K^*)
  \leq \operatorname{TV}(\widetilde Q,\widetilde Q^*)
  \leq
  \mathbb E_{\widetilde Q^*}
  \left[
    \sum_{k=0}^{K-1}
      \operatorname{TV}\!\left(
        q_k^{\widehat{\gamma}_k}(\cdot\mid X_{t_k}),
        q_k^{\gamma_k^*}(\cdot\mid X_{t_k})
      \right)
  \right].
    \end{aligned}
\end{equation}

Apply Lemma~\ref{lem:app-path-hybrid} again and, together with data processing inequality and Doob's transformation to the state paths with $M=Q^*$ and $N=P^D$, we obtain
\begin{equation}
    \begin{aligned}
        \label{eq:TV-decom-2}
        \operatorname{TV}\!\left(
    q_K^*,p_\theta^K(\cdot\mid\mathcal S)
  \right)
  \le \operatorname{TV}\left(Q^*,P^D\right)
  \leq
  \mathbb E_{Q^*}
  \left[
    \sum_{k=0}^{K-1}
    \operatorname{TV}\!\left(
      q_k^{\gamma_k^*}(\cdot\mid X_{t_k}),
      D_k(\cdot\mid X_{t_k})
    \right)
  \right].
    \end{aligned}
\end{equation}

Finally, combining \Cref{eq:TV-1} and \Cref{eq:TV-decom-2} together and applying triangle inequality, we obtain
\begin{align*}
  &\operatorname{TV}\!\left(
    \widehat{q}_K,p_\theta^K(\cdot\mid\mathcal S)
  \right) \\
  &\leq
  \mathbb E_{\widetilde Q^*}
  \Bigg[
    \sum_{k=0}^{K-1}
    \operatorname{TV}\!\left(
      q_k^{\widehat{\gamma}_k}(\cdot\mid X_{t_k}),
      q_k^{\gamma_k^*}(\cdot\mid X_{t_k})
    \right)\Bigg] +\mathbb E_{Q^*}
  \left[
    \sum_{k=0}^{K-1}
    \operatorname{TV}\!\left(
      q_k^{\gamma_k^*}(\cdot\mid X_{t_k}),
      D_k(\cdot\mid X_{t_k})
    \right)
  \right].
\end{align*}

The proof is now complete.
\end{proof}

\subsection{Bound of Inner Solver Error}
\label{app:inner-solver}

This subsection bounds the inner-solver error in
Proposition~\ref{prop:app-total-tv-decomposition}. We first establish
the convergence of the stochastic inner loop at states with nonconstant score, using the derivatives of
the dual objective in Proposition~\ref{prop:dual-derivatives} together
with the curvature bounds of Assumption~\ref{ass:curvature}, and then
convert the resulting multiplier error into an accumulated TV bound.
States with constant score contribute zero TV discrepancy between the implemented and exact-dual kernels and are handled directly.
For outer diffusion step $k$ and current sequence $x$, recall the dual
objective
\[
  g_k(\gamma;x)
  :=-\log Z_k(\gamma;x)-\gamma C_k,
\]
where $Z_k(\gamma;x)
    :=\sum_zp_\theta(z\mid x)
         \wh r_{t_{k+1}}(z)^\gamma.$

\begin{lemma}[One-step tilted-kernel error]
\label{lem:app-kernel-stability}
For every $\gamma,\gamma'\in [\gamma_{\min}, \gamma_{\max}]$ and every current sequence $x$,
\[
  \operatorname{TV}
  \!\left(
    q_k^\gamma(\cdot\mid x),q_k^{\gamma'}(\cdot\mid x)
  \right)
  \leq
  R e^{R\gamma_{\max}}
  q_k^\gamma(\mathcal J_k(x)\mid x) \cdot |\gamma-\gamma'|,
\]
where $\mathcal J_k(x):=\{y:y\neq x\}$.
\end{lemma}

\begin{remark}
The one-step tilted-kernel error is bounded by the distance between tilted parameters $\gamma$ and $\gamma'$, together with the probability of state transition $q_k^\gamma(\mathcal J_k(x)\mid x)$. In absorbing (masked) diffusion model framework, at least one masked position is revealed when a state transition happens.

\end{remark}

\begin{proof}\textbf{of \Cref{lem:app-kernel-stability}.}
At outer diffusion step $k$ with current sequence $x$, denote
$T_k(y):=\log\widehat r_{t_{k+1}}(y)$,
$p(y):=p_\theta(y\mid x)$, and $Z(\gamma) = Z_k(\gamma,x):= \sum_y p(y)e^{\gamma T_k(y)}$.  Then
\[
  q_k^s(y\mid x)=\frac{p(y)e^{sT_k(y)}}{Z(s)},
  \qquad
  Z'(s)=\sum_zp(z)e^{sT_k(z)}T_k(z).
\]

Then the first-order derivative
\begin{align*}
  \frac{\partial}{\partial s}q_k^s(y\mid x)
  &=\frac{p(y)e^{sT_k(y)}T_k(y)}{Z(s)}
    -\frac{p(y)e^{sT_k(y)}Z'(s)}{Z(s)^2} \\
  &=q_k^s(y\mid x)
    \left(T_k(y)-\frac{Z'(s)}{Z(s)}\right).
\end{align*}

Furthermore,
\[
  \frac{Z'(s)}{Z(s)}
  =\sum_zq_k^s(z\mid x)T_k(z)
  =\mathbb E_{q_k^s(\cdot\mid x)}[T_k(Y)],
\]
so substituting the derivative identity indicates
\begin{equation}
    \begin{aligned}
    \label{eq:J_k bound}
  \frac12\sum_y
  \left|\frac{\partial}{\partial s}q_k^s(y\mid x)\right|
  &=\frac12\mathbb E_{q_k^s(\cdot\mid x)}
    \left|T_k(Y)-\mathbb E_{q_k^s(\cdot\mid x)}[T_k(Y)]\right| \\
  &\leq \mathbb E_{q_k^s(\cdot\mid x)}|T_k(Y)-T_k(x)| \\
  &\leq R\cdot q_k^s(\mathcal J_k(x)\mid x).
  \end{aligned}
\end{equation}
The first inequality follows by adding and subtracting $T_k(x)$ and using
$|\mathbb E[U]|\leq\mathbb E[|U|]$.  For the second inequality, the term
vanishes when $Y=x$; when $Y\neq x$ (i.e., $Y\in \mathcal{J}_k(x)$), both $T_k(Y)$ and $T_k(x)$ lie in
$[-R,0]$.

Let $I(\gamma,\gamma') := [\min\{\gamma,\gamma'\},\max\{\gamma,\gamma'\}]$ be the closed interval with endpoints $\gamma$
and $\gamma'$.  The fundamental theorem of calculus and the triangle
inequality together with \Cref{eq:J_k bound} yield
\begin{equation}
    \begin{aligned}
    \label{eq:one-step-TV}
  \operatorname{TV}
  \!\left(q_k^\gamma(\cdot\mid x),q_k^{\gamma'}(\cdot\mid x)\right)
  & = \frac{1}{2} \sum_y \left|q_k^\gamma(y|x) - q_k^{\gamma'}(y|x)\right|\\
  &\leq
  \int_{I(\gamma,\gamma')}
  \frac12\sum_y
  \left|\frac{\partial}{\partial s}q_k^s(y\mid x)\right|\,ds \\
  &\leq
  R|\gamma-\gamma'|
  \sup_{s\in I(\gamma,\gamma')}
  q_k^s(\mathcal J_k(x)\mid x).
\end{aligned}
\end{equation}

For $s\in I(\gamma,\gamma')$,
\[
  q_k^s(\mathcal J_k(x)\mid x)
  =
  \frac{
    \sum_{y\in \mathcal{J}_k(x)} q_k^\gamma(y|x) e^{(s-\gamma)T_k(y)}
  }{
     \sum_{y} q_k^\gamma(y|x) e^{(s-\gamma)T_k(y)}
  }.
\]

\begingroup
Since $T_k(y)\in[-R,0]$, taking both extrema over the nonempty support of
$q_k^\gamma(\cdot\mid x)$ gives
\[
  \frac{
    \max_{y\in\operatorname{supp}(q_k^\gamma(\cdot\mid x))}
      e^{(s-\gamma)T_k(y)}
  }{
    \min_{y\in\operatorname{supp}(q_k^\gamma(\cdot\mid x))}
      e^{(s-\gamma)T_k(y)}
  }
  \leq e^{R|s-\gamma|}.
\]
In the expression for $q_k^s(\mathcal J_k(x)\mid x)$ above, the numerator
is at most this maximum times $q_k^\gamma(\mathcal J_k(x)\mid x)$, while
the denominator is at least this minimum. Hence the following bound holds
even when $q_k^\gamma(\mathcal J_k(x)\mid x)=0$:
\endgroup
\begin{equation}
\label{eq:bound-q(J_k)}
    q_k^s(\mathcal J_k(x)\mid x)
  \leq
  e^{R|s-\gamma|}q_k^\gamma(\mathcal J_k(x)\mid x)
  \leq
  e^{R\gamma_{\max}}q_k^\gamma(\mathcal J_k(x)\mid x).
\end{equation}

Finally, substitute \Cref{eq:bound-q(J_k)} into \Cref{eq:one-step-TV} proves the proposition.
\end{proof}

\begin{lemma}[Contraction of the projected gradient ascent map]
\label{lem:app-projected-contraction}
Fix an outer step $k$ and a state $x$ at which the inner solver is invoked. Suppose that $\wh r_{t_{k+1}}$ is nonconstant on $\operatorname{supp}p_\theta(\cdot\mid x)$ and Assumption~\ref{ass:curvature} holds. Denote unprojected and projected gradient ascent map respectively to be $\Phi_{k,x}(\gamma)$ and $\Psi_{k,x}(\gamma)$ as follows.
\begin{align*}
    &\Phi_{k,x}(\gamma) := \gamma + \rho g_k'(\gamma,x),\\
    &\Psi_{k,x}(\gamma)
:=\Pi_{[\gamma_{\min},\gamma_{\max}]}\bigl(\gamma+\rho g_k'(\gamma;x)\bigr) = \Pi_{[\gamma_{\min},\gamma_{\max}]} \Phi_{k,x}(\gamma).
\end{align*}

Whenever $0<\rho\leq 1/M$,  the exact optimizer $\gamma_k^*(x)$ is the unique fixed point of $\Psi_{k,x}$ and the contraction structure
\begin{align*}
    &|\Phi_{k,x}(\gamma)-\Phi_{k,x}(\gamma')|
  \leq(1-\rho\mu_k)|\gamma-\gamma'|,\\
  &|\Psi_{k,x}(\gamma)-\Psi_{k,x}(\gamma')|
  \leq
  (1-\rho\mu_k)|\gamma-\gamma'|,
\end{align*}
holds for all $\gamma,\gamma'\in[\gamma_{\min},\gamma_{\max}]$.
\end{lemma}

\begin{proof}\textbf{of \Cref{lem:app-projected-contraction}.}
Strong concavity and continuity on the compact interval $[\gamma_{\min},\gamma_{\max}]$ imply that
$g_k(\cdot;x)$ has a unique maximizer $\gamma_k^*(x)$, together with its first-order
optimality condition
\[
  g_k'(\gamma_k^*;x)(\gamma-\gamma_k^*)\leq0
  \qquad\text{for every }\gamma\in[\gamma_{\min},\gamma_{\max}].
\]
It includes all three possible locations of the maximizer:
\[
\begin{array}{lll}
  \gamma_{\min}<\gamma_k^*<\gamma_{\max}
    &\Longrightarrow& g_k'(\gamma_k^*;x)=0,\\
  \gamma_k^*=\gamma_{\max}
    &\Longrightarrow& g_k'(\gamma_k^*;x)\geq0,\\
  \gamma_k^*=\gamma_{\min}
    &\Longrightarrow& g_k'(\gamma_k^*;x)\leq0.
\end{array}
\]
Thus, for projection onto an interval $[\gamma_{\min},\gamma_{\max}]$, the first-order optimality condition  implies the following fixed-point identity
\[
  \gamma_k^*(x)
  =\Pi_{[\gamma_{\min},\gamma_{\max}]}\bigl(
    \gamma_k^*(x)+\rho g_k'(\gamma_k^*(x);x)
  \bigr),
\]
for every $\rho>0$.

For the unprojected ascent map
$\Phi_{k,x}(\gamma):=\gamma+\rho g_k'(\gamma;x)$, by
Proposition~\ref{prop:dual-derivatives} and Assumption~\ref{ass:curvature},
\[
  \Phi_{k,x}'(\gamma)
  =1+\rho g_k''(\gamma;x)
  \in[1-\rho M_k,1-\rho\mu_k] \subset [0, 1-\rho \mu_{k}],
\]
where the last inequality follows because $0 < \rho \le 1/M\le1/M_k$. Hence the mean-value theorem yields
\[
  |\Phi_{k,x}(\gamma)-\Phi_{k,x}(\gamma')|
  \leq(1-\rho\mu_k)|\gamma-\gamma'|.
\]
Finally, by non-expansiveness of projection operator:
$|\Pi_{[\gamma_{\min},\gamma_{\max}]}(a)-\Pi_{[\gamma_{\min},\gamma_{\max}]}(b)|\leq|a-b|$, the same contraction structure also holds for the projected gradient ascent map $\Psi_{k,x}(\gamma)$, i.e.,

\[
  |\Psi_{k,x}(\gamma)-\Psi_{k,x}(\gamma')|
  \leq
  (1-\rho\mu_k)|\gamma-\gamma'|.
\]

 The proof is now complete.
\end{proof}

\begin{proposition}[Convergence of the stochastic inner solver]
\label{prop:app-inner-convergence}
Suppose Assumption~\ref{ass:curvature} holds and $0<\rho\leq1/M$.  At outer diffusion step $k$, run the projected stochastic
gradient ascent for $J$ iterations from initialization
$\gamma_{k,0}=\widehat{\gamma}_{k-1}=\gamma_{k-1,J}
\in[\gamma_{\min},\gamma_{\max}]$, using $n$ Monte Carlo samples at each
iteration. On the $\mathcal G_k$-measurable event that
$\wh r_{t_{k+1}}$ is nonconstant on
$\operatorname{supp}p_\theta(\cdot\mid X_{t_k})$, the output
$\widehat{\gamma}_k:=\gamma_{k,J}$ satisfies
\begin{align*}
  \mathbb E\!\left[
    |\widehat{\gamma}_k-\gamma_k^*|^2\middle|\mathcal G_k
  \right]
  &\leq
  (1-\rho\mu_{\min})^{2J}\gamma_{\max}^2
  +\frac{\rho R^2}{4\mu_{\min}n}, \\
  \mathbb E\!\left[
    |\widehat{\gamma}_k-\gamma_k^*|\middle| \mathcal G_k
  \right]
  &\leq
  (1-\rho\mu_{\min})^J\gamma_{\max}
  +\sqrt{\frac{\rho R^2}{4\mu_{\min}n}},
\end{align*}
 where the conditional expectations are taken over the inner Monte Carlo randomness, conditional on \(\mathcal G_k\). Moreover, since the two augmented distributions $\widetilde Q$ and $\widetilde Q^*$ use the same conditional inner-sampling kernel, these conditional expectations are identical under them.
\end{proposition}

\begin{proof}\textbf{of \Cref{prop:app-inner-convergence}.}
For $k$-th outer step, current sequence $X_{t_k}$ and $\gamma_{k,0}$ are determined by
the previous outer step, thus they are both $\mathcal G_k$-measurable. It then implies the optimizer $\gamma_k^*(X_{t_k})$ is also $\mathcal G_k$-measurable since the optimization problem is deterministic given $X_{t_k}$. Define the
inner-loop filtration
\begin{equation}
\label{eq:inner-loop-filtration}
  \mathcal F_{k,j}^{\mathrm{in}}
  :=\mathcal G_k\vee
  \sigma\!\left(
    Y_{k,\ell,i}:1\leq\ell\leq j,\ 1\leq i\leq n
  \right),
  \qquad j=0,\ldots,J,
\end{equation}
where $\sigma(\cdot)$ stands for the sigma algebra.
Thus $\mathcal F_{k,j}^{\mathrm{in}}$ contains the outer history
$\mathcal G_k$ and all Monte Carlo samples drawn in the first $j$ inner
iterations.  In particular,
$\mathcal F_{k,0}^{\mathrm{in}}=\mathcal G_k$ and
$\mathcal F_{k,J}^{\mathrm{in}}=\mathcal G_k^+$.

At inner iteration $j$, the algorithm conditionally draws $n$ Monte Carlo samples
\[
  Y_{k,j,i}\mid\mathcal F_{k,j-1}^{\mathrm{in}}
  \stackrel{\mathrm{i.i.d.}}{\sim}
  q_k^{\gamma_{k,j-1}}(\cdot\mid X_{t_k}),
  \qquad i=1,\ldots,n,
\]
to estimate the gradient $g'(\gamma_{k,j-1};X_{t_k})$ by
\[
  \widehat g'_{k,j}(\gamma_{k,j-1};X_{t_k})
  :=\frac1n\sum_{i=1}^n
  [-\log\widehat r_{t_{k+1}}(Y_{k,j,i})]-C_k,
\]
and updates $\gamma_{k,j}$ by projected gradient ascent
\[
  \gamma_{k,j}
  =\Pi_{[\gamma_{\min},\gamma_{\max}]}\bigl(
    \gamma_{k,j-1}
    +\rho\widehat g'_{k,j}(\gamma_{k,j-1};X_{t_k})
  \bigr).
\]

 Denote the noise of gradient estimator
\[
  \zeta_{k,j-1}
  :=\widehat g'_{k,j}(\gamma_{k,j-1};X_{t_k})
    -g_k'(\gamma_{k,j-1};X_{t_k}).
\]

Conditioned on $\mathcal F_{k,j-1}^{\mathrm{in}}$, $X_{t_k}$ and
$\gamma_{k,j-1}$ are fixed, while
$\{Y_{k,j,i}\}_{i=1}^n$ are independently drawn from the same distribution
$q_k^{\gamma_{k,j-1}}(\cdot\mid X_{t_k})$. Proposition~\ref{prop:dual-derivatives}
and linearity of conditional expectation therefore give
\begin{equation}
\label{eq:conditional-expectation-noise}
    \mathbb E\!\left[
    \zeta_{k,j-1}
    \mid\mathcal F_{k,j-1}^{\mathrm{in}}
  \right] =
  \mathbb E\!\left[
    \widehat g'_{k,j}(\gamma_{k,j-1};X_{t_k})
    \mid\mathcal F_{k,j-1}^{\mathrm{in}}
  \right]
  -g_k'(\gamma_{k,j-1};X_{t_k}) = 0.
\end{equation}

 Conditional
independence also yields
\begin{equation}
\label{eq:conditional-variance-noise}
\begin{aligned}
  \mathrm{Var}(\zeta_{k,j-1}\mid\mathcal F_{k,j-1}^{\mathrm{in}})
  &=\operatorname{Var}\!\left(
    \widehat g'_{k,j}(\gamma_{k,j-1};X_{t_k})
    \mid\mathcal F_{k,j-1}^{\mathrm{in}}
  \right)\\
&=\frac{1}{n}\operatorname{Var}_{q_k^{\gamma_{k,j-1}}(\cdot\mid X_{t_k})}
    \!\left(\log\widehat r_{t_{k+1}}(Y)\right) \\
    &\leq\frac{R^2}{4n}.
    \end{aligned}
\end{equation}

The projected stochastic gradient ascent and the fixed-point identity in
Lemma~\ref{lem:app-projected-contraction} imply
\[
\begin{aligned}
  \gamma_{k,j}
  &=\Pi_{[\gamma_{\min},\gamma_{\max}]}
    \!\left(\Phi_{k,X_{t_k}}(\gamma_{k,j-1})+\rho\zeta_{j-1}\right),\\
  \gamma_k^*(X_{t_k})
  &=\Pi_{[\gamma_{\min},\gamma_{\max}]}
    \!\left(\Phi_{k,X_{t_k}}\!\left(\gamma_k^*(X_{t_k})\right)\right).
\end{aligned}
\]

By non-expansiveness of projection and the tower property, we obtain the recursion
\begin{align*}
  &\mathbb{E} \left[\left(\gamma_{k,j} - \gamma_k^*(X_{t_k})\right)^2 \middle| \mathcal G_k\right]\\
  &=\mathbb{E}\!\left[
      \mathbb{E}\!\left[
        \left(\gamma_{k,j}-\gamma_k^*(X_{t_k})\right)^2
        \middle|\mathcal F_{k,j-1}^{\mathrm{in}}
      \right]
      \middle|\mathcal G_k
    \right]\\
  &\leq \mathbb{E}\Bigg[
      \mathbb{E}\Bigg[
      \Bigl(
        \Phi_{k,X_{t_k}}(\gamma_{k,j-1})
        -\Phi_{k,X_{t_k}}\!\left(\gamma_k^*(X_{t_k})\right)
        +\rho\zeta_{j-1}
      \Bigr)^2
      \,\Bigm|\,\mathcal F_{k,j-1}^{\mathrm{in}}\Bigg]
      \,\Bigm|\,\mathcal G_k\Bigg]\\
  &= \mathbb{E}\Bigg[
      \mathbb{E}\Bigg[
      \Bigl(
        \Phi_{k,X_{t_k}}(\gamma_{k,j-1})
        -\Phi_{k,X_{t_k}}\!\left(\gamma_k^*(X_{t_k})\right)
      \Bigr)^2
      \\[-0.3em]
  &\hspace{4em}
      +2\rho\Bigl(
        \Phi_{k,X_{t_k}}(\gamma_{k,j-1})
        -\Phi_{k,X_{t_k}}\!\left(\gamma_k^*(X_{t_k})\right)
      \Bigr)\zeta_{j-1}
      +\rho^2\zeta_{j-1}^2
      \,\Bigm|\,\mathcal F_{k,j-1}^{\mathrm{in}}\Bigg]
      \,\Bigm|\,\mathcal G_k\Bigg]\\
  &\leq \mathbb{E}\!\left[
      (1-\rho\mu_{\min})^2
      \left(\gamma_{k,j-1}-\gamma_k^*(X_{t_k})\right)^2
      \middle|\mathcal G_k
    \right]
    +\frac{\rho^2R^2}{4n},
\end{align*}
where the last inequality follows from the unprojected contraction in \Cref{lem:app-projected-contraction}, conditional expectation and variance of noise $\zeta_{k,j-1}$ in \Cref{eq:conditional-expectation-noise} and \Cref{eq:conditional-variance-noise} respectively.

Applying this recursion inequality above successively for $j=1,\ldots,J$ gives
\begin{align*}
    \mathbb E\left[\left(\widehat{\gamma}_k - \gamma_k^*\right)^2\middle|\mathcal G_k\right]
  & =\mathbb E\left[\left(\gamma_{k,J} - \gamma_k^*(X_{t_k})\right)^2\middle|\mathcal G_k\right]\\
  &\leq
  (1-\rho \mu_{\min})^{2J}(\gamma_{k,0} - \gamma_k^*(X_{t_k}))^2
  +\frac{\rho^2R^2}{4n}
   \sum_{j=0}^{J-1}(1-\rho \mu_{\min})^{2j} \\
  &=(1-\rho \mu_{\min})^{2J}(\gamma_{k,0} - \gamma_k^*(X_{t_k}))^2
   +\frac{\rho^2R^2}{4n}\cdot
     \frac{1-(1-\rho \mu_{\min})^{2J}}{1-(1-\rho \mu_{\min})^2} \\
  &\leq
  (1-\rho \mu_{\min})^{2J}\gamma_{\max}^2
  +\frac{\rho R^2}{4n\mu_{\min}},
\end{align*}
where the last inequality follows because
$1-(1-\rho\mu_{\min})^2
  =\rho\mu_{\min}(2-\rho\mu_{\min})
  \geq\rho\mu_{\min}$, and both the initialization $\gamma_{k,0}$ and the optimizer $\gamma_k^*(X_{t_k})$
belong to $[\gamma_{\min},\gamma_{\max}]$.

Finally, using Jensen's Inequality and $\sqrt{a+b} \le \sqrt{a} + \sqrt{b}$, we can obtain
\begin{align*}
   \mathbb E\left[\left|\widehat{\gamma}_k -\gamma_k^*\right|\middle|\mathcal G_k\right]
  \leq
  \sqrt{ \mathbb E\left[\left(\widehat{\gamma}_k - \gamma_k^*\right)^2\middle|\mathcal G_k\right]}
  \leq
  (1-\rho\mu_{\min})^J\gamma_{\max}
  +\sqrt{\frac{\rho R^2}{4\mu_{\min}n}}.
\end{align*}
The proof is now complete.
\end{proof}

\begin{proposition}[Bound of inner-solver error]
\label{prop:app-k-free-inner}
 The inner-solver error term in \Cref{prop:app-total-tv-decomposition} satisfies
\[
  \mathbb E_{\widetilde Q^*}
  \left[
    \sum_{k=0}^{K-1}
    \operatorname{TV}\!\left(
      q_k^{\widehat{\gamma}_k}(\cdot\mid X_{t_k}),
      q_k^{\gamma_k^*}(\cdot\mid X_{t_k})
    \right)
  \right]
  \leq
  R e^{R\gamma_{\max}}L \left((1-\rho\mu_{\min})^J\gamma_{\max}
  +\sqrt{\frac{\rho R^2}{4\mu_{\min}n}}\right).
\]
\end{proposition}

\begin{proof}\textbf{of \Cref{prop:app-k-free-inner}.}
Condition on $\mathcal G_k$. First suppose that
$\wh r_{t_{k+1}}$ is nonconstant on
$\operatorname{supp}p_\theta(\cdot\mid X_{t_k})$.
Applying Lemma~\ref{lem:app-kernel-stability} with
$\gamma=\gamma_k^*(X_{t_k})$ and $\gamma'=\widehat{\gamma}_k$ gives
\begin{equation}
\label{eq:TV-single}
\operatorname{TV}\!\left(
    q_k^{\widehat{\gamma}_k}(\cdot\mid X_{t_k}),
    q_k^{\gamma_k^*}(\cdot\mid X_{t_k})
  \right)
  \leq
  R e^{R\gamma_{\max}}
  q_k^{\gamma_k^*}
  (\mathcal J_k(X_{t_k})\mid X_{t_k})
  |\widehat{\gamma}_k-\gamma_k^*|.
\end{equation}

\begingroup
The factor $q_k^{\gamma_k^*}(\mathcal J_k(X_{t_k})\mid X_{t_k})$ is
$\mathcal G_k$-measurable. Taking conditional expectations in
\Cref{eq:TV-single} and applying \Cref{prop:app-inner-convergence} yields
\begin{equation}
    \begin{aligned}
    \label{eq:TV-single-2}
  &\mathbb E_{\widetilde Q^*}
  \left[
    \operatorname{TV}\!\left(
      q_k^{\widehat{\gamma}_k}(\cdot\mid X_{t_k}),
      q_k^{\gamma_k^*}(\cdot\mid X_{t_k})
    \right)\middle|\mathcal G_k
  \right] \\
  &\quad\leq R e^{R\gamma_{\max}}
    q_k^{\gamma_k^*}
    (\mathcal J_k(X_{t_k})\mid X_{t_k}) \\
  &\qquad\quad\cdot
  \left((1-\rho\mu_{\min})^J\gamma_{\max}
  +\sqrt{\frac{\rho R^2}{4\mu_{\min}n}}\right).
\end{aligned}
\end{equation}

If instead the learned score is constant on the candidate support, then
$q_k^\gamma(\cdot\mid X_{t_k})=p_\theta(\cdot\mid X_{t_k})$ for every
$\gamma\in\Gamma$. The TV discrepancy on the left of
\Cref{eq:TV-single-2} is therefore zero, so the same bound holds because
its right-hand side is nonnegative. Thus \Cref{eq:TV-single-2} holds at
every state, without requiring the learned score to be nonconstant on the candidate support.

Taking total expectations in \Cref{eq:TV-single-2}, using the $Q^*$
state marginal of $\widetilde Q^*$, and summing over $k$ gives
\endgroup
\begin{equation}
    \begin{aligned}
    \label{eq:tv-sum}
  &\mathbb E_{\widetilde Q^*}
  \left[
    \sum_{k=0}^{K-1}
    \operatorname{TV}\!\left(
      q_k^{\widehat{\gamma}_k}(\cdot\mid X_{t_k}),
      q_k^{\gamma_k^*}(\cdot\mid X_{t_k})
    \right)
  \right] \\
  &\quad\leq
  R e^{R\gamma_{\max}} \left((1-\rho\mu_{\min})^J\gamma_{\max}
  +\sqrt{\frac{\rho R^2}{4\mu_{\min}n}}\right)\cdot
  \sum_{k=0}^{K-1}
  \mathbb E_{X_{t_k}\sim Q^*}
  \left[
    q_k^{\gamma_k^*}
    (\mathcal J_k(X_{t_k})\mid X_{t_k})
  \right].
\end{aligned}
\end{equation}

It remains to control the state-transition probability summation. The positivity of
$\widehat r_{t_{k+1}}$ on the support of $p_\theta$ implies
\[
  q_k^{\gamma_k^*}(y\mid x)>0
  \quad\Longleftrightarrow\quad
  p_\theta(y\mid x)>0.
\]

Consequently, the tilted chain $Q^*$ inherits the absorbing structure of the
pretrained chain: a transition can reveal masked positions but cannot remask
a position or alter an already revealed token. By the tower property,

\begin{equation}
    \label{eq:bounded-by-L}
    \begin{aligned}
  \sum_{k=0}^{K-1}
  \mathbb E_{X_{t_k}\sim Q^*}
  \left[
    q_k^{\gamma_k^*}
    (\mathcal J_k(X_{t_k})\mid X_{t_k})
  \right] &=
  \mathbb E_{Q^*}
  \left[
    \sum_{k=0}^{K-1}
    \mathbf 1\{X_{t_{k+1}}\neq X_{t_k}\}
  \right]\\
  &\le \mathbb E_{Q^*}\left[\sum_{\ell=1}^L\sum_{k=0}^{K-1}
  \mathbf 1\{X_{t_{k+1}}^{(\ell)}
             \neq X_{t_k}^{(\ell)}\}\right]\\
    & \le L,
\end{aligned}
\end{equation}
where $X_{t_k}^{(\ell)}$ denotes the $\ell$ coordinate of sequence $X_{t_k}$, and the last inequality holds because masked diffusion model allows each coordinate to be unmasked at most once.

Substituting \Cref{eq:bounded-by-L} into the \Cref{eq:tv-sum} completes the proof.
\end{proof}

\subsection{Systematic Error: Classifier and Guidance-Mismatch Error}
\label{app:classifier-error}

Recall from \Cref{eq:cbg-alive-set} the true alive candidate set at $k$-th outer diffusion step
\[
  \mathcal A_k(x)
  :=\{y:p_\theta(y\mid x)>0,\ r^*_{t_{k+1}}(y)>0\}
\]
and the true Doob kernel from \Cref{def:true-doob}
\[
  D_k(y\mid x)
  :=p_\theta(y\mid x)
    \frac{r^*_{t_{k+1}}(y)}{r^*_{t_k}(x)}.
\]

The exact-budget kernel can differ from the Doob kernel in two ways: it can
leak mass outside the true alive set, and its relative weights within that
set can be distorted.  We first control an exponential reweighting by the
oscillation of its log-weight and then combine this bound with the leakage
probability.

\begin{lemma}[Oscillation bound for exponential tilts]
\label{lem:app-oscillation-tv}
Let $P$ and $Q$ be probability distributions on the same finite support,
and suppose
\[
  Q(y)=\frac{P(y)e^{h(y)}}{\sum_zP(z)e^{h(z)}}.
\]
If $\operatorname{osc}(h):=\sup_yh(y)-\inf_yh(y)\leq\eta$, then
\[
  \operatorname{TV}(P,Q)\leq\tanh(\eta/4),
\]
where $\tanh(x) = \frac{e^x - e^{-x}}{e^x + e^{-x}} \in [-1,1]$.
\end{lemma}

\begin{proof}\textbf{of \Cref{lem:app-oscillation-tv}.}   
Set
\[
  w(y):=\frac{e^{h(y)}}{\sum_zP(z)e^{h(z)}}.
\]
Then $Q(y)=P(y)w(y)$, and normalization of $Q$ gives
\[
  \mathbb E_P[w]
  =\sum_yP(y)\frac{Q(y)}{P(y)}
  =\sum_yQ(y)=1.
\]
Here the quotient $Q(y)/P(y)$ is only used on the common support, where
$P(y)>0$.  Let
\[
  m:=\min_yw(y),\qquad M:=\max_yw(y).
\]

Since the $\mathbb E_P[w] = 1$, then necessarily $m\leq1\leq M$; otherwise all
values of $w$ would lie strictly on the same side of their mean.  Also,
the normalizing constant in $w$ cancels in the ratio of its extreme values,
so
\[
  \frac{M}{m}
  =\frac{\max_y e^{h(y)}}{\min_y e^{h(y)}}
  =\exp\!\left(\max_yh(y)-\min_yh(y)\right)
  \leq e^\eta.
\]

Moreover,
\[
  \operatorname{TV}(P,Q)
  =\frac12\mathbb E_P|w-1|
  =\mathbb E_P[(w-1)_+].
\]
The last equality follows because
$\mathbb E_P[w-1]=0$, then the positive and negative parts of $w-1$ therefore
have the same expectation.

If $m=M$, then $w$ is constant; since $\mathbb E_P[w]=1$,
we have $w(y)=1$ on the common support and therefore $P=Q$. Thus
$\operatorname{TV}(P,Q)=0\leq\tanh(\eta/4)$, because $\eta\geq0$.
We may henceforth assume $m<1<M$.
Every $u\in[m,M]$ can then be written as
\[
  u=\frac{M-u}{M-m}m+\frac{u-m}{M-m}M.
\]

Convexity of $\phi(u):=(u-1)_+$ then yields $\forall u \in [m,M]$
\[
  (u-1)_+
  \leq
  \frac{M-u}{M-m}(m-1)_+
  +\frac{u-m}{M-m}(M-1)_+ = \frac{u-m}{M-m}(M-1),
\]
where the last equality follows because $m\leq1\leq M$, then we have $(m-1)_+=0$ and
$(M-1)_+=M-1$.  Substitute $u=w(Y)$ and take $P$-expectations, we obtain
\begin{align*}
  \mathbb E_P[(w-1)_+]
  &\leq
  \frac{\mathbb E_P[w]-m}{M-m}(M-1) \\
  &=\frac{(1-m)(M-1)}{M-m}.
\end{align*}
Consequently,
\[
  \operatorname{TV}(P,Q)
  \leq
  \frac{(1-m)(M-1)}{M-m}.
\]

Now, it remains to show that $\frac{(1-m)(M-1)}{M-m} \le \mathrm{tanh}(\frac{\eta}{4})$.

Set $a:=M/m>1$. Then $M=am$ and $m\in[1/a,1]$.
For fixed $a$, substitution of $M=am$ gives
\begin{align*}
  F_a(m)
  & := \frac{(1-m)(M-1)}{M-m}\\
  &=\frac{(1-m)(am-1)}{am-m} \\
  &=\frac{a+1-am-m^{-1}}{a-1}.
\end{align*}

Differentiating over $m$ on $(1/a,1)$ yields
\[
  F_a'(m)=\frac{-a+m^{-2}}{a-1}.
\]
Thus $F_a'(m)>0$ for $m<a^{-1/2}$ and $F_a'(m)<0$ for
$m>a^{-1/2}$.  The unique maximum is attained at
$m=a^{-1/2}$, for which $M=am=a^{1/2}$. Therefore,
\[
  \max_{m\in [1/a,1]} F_a(m) = F_a(a^{-1/2})
  =\frac{\sqrt a-1}{\sqrt a+1}.
\]
Consequently,
\[
  \operatorname{TV}(P,Q)
  \leq
  \frac{\sqrt a-1}{\sqrt a+1}
  \leq
  \frac{e^{\eta/2}-1}{e^{\eta/2}+1}
  =\tanh(\eta/4),
\]
where the second inequality uses $a\leq e^\eta$ and monotonicity of
$u\mapsto(\sqrt u-1)/(\sqrt u+1)$ for $u\geq1$.

The proof is now complete.
\end{proof}

\begin{proposition}[Bound of systematic error]
\label{prop:app-one-step-classifier}
Recall from \Cref{eq:cbg-leakage,eq:cbg-shape-error} that,
for a state $x$ with $r^*_{t_k}(x)>0$,
\begin{align*}
  \ell_k^*(x)
  &=q_k^{\gamma_k^*(x)}(\mathcal A_k(x)^c\mid x), \\
  \eta_k^*(x)
  &=
  \operatorname{osc}_{\mathcal A_k(x)}
  \left[
    \gamma_k^*(x)\log\widehat r_{t_{k+1}}(y)
    -\log r^*_{t_{k+1}}(y)
  \right].
\end{align*}
As specified after \Cref{eq:cbg-leakage,eq:cbg-shape-error},
$\ell_k^*(x)=1$ and $\eta_k^*(x)=0$ whenever $r^*_{t_k}(x)=0$.

Then,
\[
  \operatorname{TV}
  \!\left(q_k^{\gamma_k^*}(\cdot\mid x),D_k(\cdot\mid x)\right)
  \leq
  \ell_k^*(x)
  +(1-\ell_k^*(x))\tanh\!\left(\frac{\eta_k^*(x)}4\right).
\]

Furthermore,
the systematic error is bounded by
\begin{align*}
    &\mathbb E_{Q^*}
  \Bigg[
    \sum_{k=0}^{K-1}
    \operatorname{TV}\!\left(
      q_k^{\gamma_k^*}(\cdot\mid X_{t_k}),
      D_k(\cdot\mid X_{t_k})
    \right)\Bigg]\\
    &\le
    \sum_{k=0}^{K-1}
  \mathbb E_{X_{t_k}\sim Q^*}
  \left[
    \ell_k^*(X_{t_k})
    +(1-\ell_k^*(X_{t_k}))
      \tanh\!\left(\frac{\eta_k^*(X_{t_k})}{4}\right)
  \right].
\end{align*}

\end{proposition}

\begin{proof}\textbf{of \Cref{prop:app-one-step-classifier}.} First suppose $r^*_{t_k}(x)=0$. By tower property, we have \(
  r^*_{t_k}(x) = \sum_{y\in\mathcal A_k(x)}
  p_\theta(y\mid x)r^*_{t_{k+1}}(y) = 0
  .
\)
Thus $\mathcal A_k(x) :=\{y:p_\theta(y\mid x)>0,\ r^*_{t_{k+1}}(y)>0\} =  \varnothing$ and $\ell_k^*(x)=1$. In this case, the right-hand side
of the claimed inequality equals one, so the result is consistent with the
universal bound $\operatorname{TV}(\cdot,\cdot)\leq1$.

Now suppose $r^*_{t_k}(x)>0$. 
Because by Assumption~\ref{ass:imperfect} $\widehat r_{t_{k+1}} \ge \underline{r} > 0$ is strictly positive on the support of
$p_\theta$, then we have $q_k^{\gamma_k^*}(\mathcal{A}_k(x)|x) >0$.  Hence $\ell_k^*(x)<1$ and the alive-conditioned transition kernel
\(
  q_k^{\gamma_k^*}(y\mid x,\mathcal A_k(x))
\)
is well defined.

Define
\[
  h_k^*(y;x)
  :=
  \gamma_k^*(x)\log\widehat r_{t_{k+1}}(y)
  -\log r^*_{t_{k+1}}(y).
\]

Then we have, for $y\in\mathcal A_k(x)$,
\begin{align*}
  q_{k}^{\gamma_k^*}(y\mid x,\mathcal{A}_k(x))
  =
  \frac{p_\theta(y\mid x)
    \widehat r_{t_{k+1}}(y)^{\gamma_k^*}}
  {\displaystyle
    \sum_{z\in\mathcal A_k(x)}p_\theta(z\mid x)
    \widehat r_{t_{k+1}}(z)^{\gamma_k^*}}
  =
  \frac{D_k(y\mid x)e^{h_k^*(y;x)}}
  {\displaystyle\sum_{z\in\mathcal A_k(x)}
    D_k(z\mid x)e^{h_k^*(z;x)}},
\end{align*}

Thus the alive-conditioned transition kernel $q_k^{\gamma_k^*}(\cdot |x,\mathcal{A}_k(x))$ is exactly an exponential tilt of
$D_k(\cdot\mid x)$ on their common support $\mathcal A_k(x)$.  By definition,
$\operatorname{osc}_{\mathcal A_k(x)}h_k^*(\cdot;x)=\eta_k^*(x)$, so
Lemma~\ref{lem:app-oscillation-tv} gives
\[
  \operatorname{TV}
  \!\left(q_{k}^{\gamma_k^*}(\cdot\mid x,\mathcal{A}_k(x)),D_k(\cdot\mid x)\right)
  \leq\tanh\!\left(\frac{\eta_k^*(x)}4\right).
\]

Based on the total probability formula, we have
\[
  q_k^{\gamma_k^*}(y|x)
  =(1-\ell_k^*)\cdot q_{k}^{\gamma_k^*}(y|x,\mathcal{A}_k(x))
   +\ell_k^* \cdot q_{k}^{\gamma_k^*}(y|x,\mathcal{A}^c_k(x)).
\]

  Now we can bound the total variation between  $q_k^{\gamma_k^*}$ and $D_k$ as follows.
\begin{align*}
  \operatorname{TV}(q_k^{\gamma_k^*},D_k)
  &=\frac12\sum_y\Bigl|
    (1-\ell_k^*)\cdot
      \bigl(q_{k}^{\gamma_k^*}(y\mid x,\mathcal{A}_k(x))-D_k(y\mid x)\bigr)
    +\ell_k^*\cdot
      \bigl(q_{k}^{\gamma_k^*}(y\mid x,\mathcal{A}^c_k(x))-D_k(y\mid x)\bigr)
    \Bigr| \\
  &\leq
  \ell_k^*\cdot \operatorname{TV}(q_{k}^{\gamma_k^*}(\cdot |x,\mathcal{A}^c_k(x)),D_k)
  +(1-\ell_k^*)\cdot
   \operatorname{TV}(q_{k}^{\gamma_k^*}(\cdot |x,\mathcal{A}_k(x)),D_k) \\
  &\leq
  \ell_k^*
  +(1-\ell_k^*)\cdot \tanh\!\left(\frac{\eta_k^*}{4}\right).
\end{align*}

Finally, take expectation on $Q^*$ and sum them up, and we obtain
\begin{align*}
    &\mathbb E_{Q^*}
  \Bigg[
    \sum_{k=0}^{K-1}
    \operatorname{TV}\!\left(
      q_k^{\gamma_k^*}(\cdot\mid X_{t_k}),
      D_k(\cdot\mid X_{t_k})
    \right)\Bigg]\\
    &\le
    \sum_{k=0}^{K-1}
  \mathbb E_{X_{t_k}\sim Q^*}
  \left[
    \ell_k^*(X_{t_k})
    +(1-\ell_k^*(X_{t_k}))
      \tanh\!\left(\frac{\eta_k^*(X_{t_k})}{4}\right)
  \right].
\end{align*}

The proof is now complete.
\end{proof}

\subsection{{Proof of Theorem~\ref{thm:main-tv}}}
\label{app:proof-main-result}

Proposition~\ref{prop:app-total-tv-decomposition} separates the terminal
error into two accumulated one-step terms.  Proposition~\ref{prop:app-k-free-inner} bounds the first inner solve error, and the Proposition~\ref{prop:app-one-step-classifier} bounds
the second systematic error by its leakage probability and alive-support shape error.
Substitution gives
\[
\begin{aligned}
  \operatorname{TV}
  \!\left(\widehat{q}_K,p_\theta^K(\cdot\mid\mathcal S)\right)
  \leq\;&
  R\,e^{\gamma_{\max}R}L\left((1-\rho\mu_{\min})^J\gamma_{\max}
  +\sqrt{\frac{\rho R^2}{4\mu_{\min}n}}\right)\\
  &+
  \sum_{k=0}^{K-1}
  \mathbb E_{X_{t_k}\sim Q^*}
  \left[
    \ell_k^*(X_{t_k})
    +(1-\ell_k^*(X_{t_k}))
    \tanh\!\left(\frac{\eta_k^*(X_{t_k})}{4}\right)
  \right].
\end{aligned}
\]

This proves \Cref{eq:modelcond}. It remains to establish the
data-conditional bound in \Cref{eq:datacond}.

By the triangle inequality,
\[
  \operatorname{TV}\!\left(\widehat q_K,p_{\mathrm{data}}(\cdot\mid\mathcal S)\right)
  \leq
  \operatorname{TV}\!\left(\widehat q_K,p_\theta^K(\cdot\mid\mathcal S)\right)
  +\operatorname{TV}\!\left(p_\theta^K(\cdot\mid\mathcal S),
                           p_{\mathrm{data}}(\cdot\mid\mathcal S)\right),
\]
and the first term is bounded by \Cref{eq:modelcond}. For the
second term, let $P$ and $Q$ be probability measures on $\mathcal X^L$
with $P(\mathcal S)>0$ and $Q(\mathcal S)>0$.  Both conditionals
$P(\cdot\mid\mathcal S)$ and $Q(\cdot\mid\mathcal S)$ are supported on
$\mathcal S$, so it suffices to consider events $A\subseteq\mathcal S$,
for which
\[
\begin{aligned}
  \left|\frac{P(A)}{P(\mathcal S)}-\frac{Q(A)}{Q(\mathcal S)}\right|
  &=\left|\frac{P(A)-Q(A)}{P(\mathcal S)}
        +\frac{Q(A)}{Q(\mathcal S)}\cdot\frac{Q(\mathcal S)-P(\mathcal S)}{P(\mathcal S)}\right| \\
  &\leq\frac{|P(A)-Q(A)|+|Q(\mathcal S)-P(\mathcal S)|}{P(\mathcal S)}
  \leq\frac{2\operatorname{TV}(P,Q)}{P(\mathcal S)},
\end{aligned}
\]
using $Q(A)/Q(\mathcal S)\leq1$ and $|P(B)-Q(B)|\leq\operatorname{TV}(P,Q)$
for every event $B$.  Taking the supremum over $A\subseteq\mathcal S$
gives
$\operatorname{TV}(P(\cdot\mid\mathcal S),Q(\cdot\mid\mathcal S))
 \leq 2\operatorname{TV}(P,Q)/P(\mathcal S)$.
Since total variation is symmetric, the claim follows with
$P=p_{\mathrm{data}}$ and $Q=p_\theta^K$, for which
$P(\mathcal S)=p_{\mathrm{data}}(\cS)>0$ and $Q(\mathcal S)=p_\theta^K(\cS)>0$.
Combining the resulting conditioning bound with the triangle inequality
above and \Cref{eq:modelcond} yields \Cref{eq:datacond}, completing the
proof.